\documentclass{article}

\PassOptionsToPackage{numbers, compress}{natbib}
\usepackage[preprint]{icwm}

\usepackage[utf8]{inputenc}
\usepackage[T1]{fontenc}
\usepackage{hyperref}
\usepackage{url}
\usepackage{booktabs}
\usepackage{amsfonts}
\usepackage{amsmath}
\usepackage{amssymb}
\usepackage{amsthm}
\usepackage{nicefrac}
\usepackage{microtype}
\usepackage{xcolor}
\usepackage{graphicx}
\usepackage{multirow}
\usepackage{algorithm}
\usepackage{algorithmic}
\usepackage{enumitem}

\hypersetup{
  colorlinks=true,
  linkcolor=blue!60!black,
  citecolor=teal!70!black,
  urlcolor=blue!60!black,
}

\newtheorem{proposition}{Proposition}
\newtheorem{theorem}{Theorem}

\newcommand{\orbit}{\textsc{ORBIT}}
\newcommand{\orbitroll}{\textsc{ORBIT-Rollout}}
\newcommand{\orbitsel}{\textsc{ORBIT-Select}}
\newcommand{\orbitplan}{\textsc{ORBIT-Plan}}
\newcommand{\orbittrim}{\textsc{ORBIT-Trim}}
\newcommand{\R}{\mathbb{R}}
\newcommand{\E}{\mathbb{E}}
\newcommand{\Var}{\mathrm{Var}}
\newcommand{\M}{\mathcal{M}_z}

\title{\orbit{}: On-Manifold Bayesian Rollout Inference and Planning for World Models}

\author{%
  Swapnil Parekh\\
  Intuit\\
  \texttt{swapnil\_parekh@intuit.com}
}

\begin{document}

\maketitle

\begin{abstract}
Physical world models that adapt instantaneously when hidden physical parameters shift at deployment are essential for reliable simulation, model-based control, and future imagined reinforcement learning. Yet under unfamiliar friction, mass, joint damping, or restitution, standard test-time calibration breaks down: averaging physics embeddings and running test-time gradients both degrade accuracy and fail under mismatched clips. Across four 2D/3D domains and three world-model architectures, mechanistic diagnostics and manifold-projection tests uncover the practical consequences of two established squared-error bias-variance principles in frozen world models. First (\textbf{Law~1}), physics encoders concentrate representations along a curved, low-dimensional structure where curvature and mismatch distort latent averaging in some regimes, whereas behavior-space aggregation stays on valid clips and captures variance reduction ($-\Var_w$) and reliability weighting. Second (\textbf{Law~2}), averaging trajectories before scoring quadratic goal costs drops the variance penalty $\Var_w$, letting planners exploit disagreement instead of hedging against it. Guided by both principles, we introduce \textbf{\orbit{}} (\emph{On-Manifold Bayesian Rollout Inference and Planning}), a training-free, zero-backpropagation framework using scale-bounded, median-floored cross-clip consistency with generalized Gibbs weighting and two iterative reliability reweighting steps. Operating purely in trajectory space, \orbit{} applies natively to token-conditioned, prefix-conditioned, and JEPA world models, outperforming representation averaging, aggregate tuned TTO, and compute-matched baselines across clean, contaminated, and OOD regimes while achieving competitive closed-loop control with a privileged oracle without simulator parameters.
\end{abstract}

\section{Introduction}
\label{sec:intro}

World models offer embodied agents a learned internal simulator for imagining future outcomes, planning physical interactions, and ultimately improving policies through imagined rollouts, model-based reinforcement learning (RL), and self-play without risky real-world trial and error~\citep{ha2018worldmodels,hafner2020dreamer,bruce2024genie,yang2024unisim,hafner2025dreamerv3,liao2026supermimic}. Realizing this vision requires models that adapt across unfamiliar physical laws as readily as visual scenes. When an agent encounters a heavier puck, a slicker table, a stiffer joint, or a livelier bounce at deployment, its world model must calibrate immediately from a handful of unlabeled interaction clips, without updating network weights, observing rewards, or accessing ground-truth simulator parameters. Recent in-context world models~\citep{zhou2024dinowm,maes2026leworldmodel,luo2026physicalworld} enable this by conditioning frozen visual predictors on exploratory clips encoded as latent physics tokens or raw visual prefixes.

Even with strong frozen backbones, a foundational question remains open: \emph{how should a world model combine multiple, potentially noisy or mismatched test-time clips for accurate long-horizon imagination and reliable closed-loop control?} Standard intuition favors averaging physics embeddings into a single consensus vector, or running gradient-based test-time optimization (TTO) to refine a latent physics descriptor against observed transitions. In practice, both strategies routinely underperform on clean context pools and collapse when even a fraction of clips originate from mismatched physical regimes.

\begin{figure}[t]
  \centering
  \includegraphics[width=0.88\linewidth]{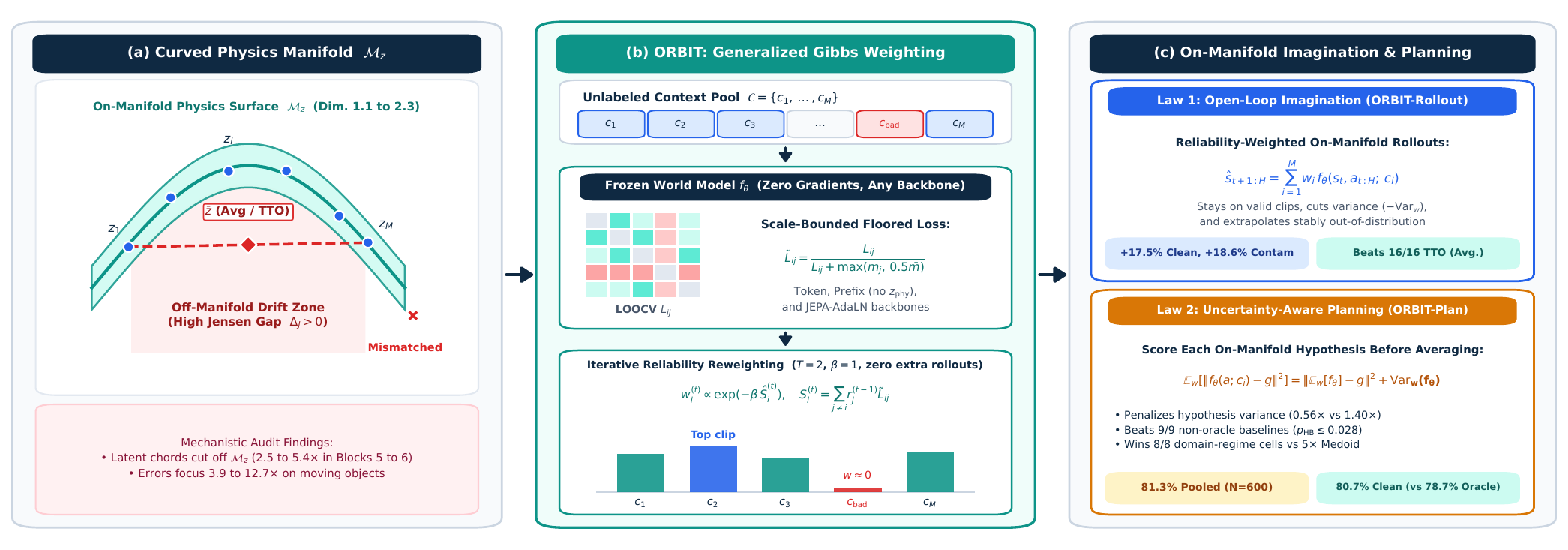}
  \caption{\textbf{Overview of \orbit{}.} \textbf{(a)}~Physics encoders concentrate dynamics along a curved, low-dimensional structure $\M$; linear chords and gradient steps drift off-manifold under mismatch. \textbf{(b)}~\orbit{} stays on valid clips via a scale-bounded, median-floored LOOCV rollout loss matrix and two iterative reliability reweighting steps with zero backpropagation, suppressing mismatched clips ($w \approx 0$). \textbf{(c)}~One unified weighting drives Law-1 open-loop rollouts (\orbitroll{}) and Law-2 planning (\orbitplan{}).}
  \label{fig:hero}
\end{figure}

Inspired by forensic representation analyses in vision transformers~\citep{darcet2024registers}, we investigate this failure through \textbf{mechanistic diagnostics and manifold-projection interventions}, uncovering the practical impact of two structural principles (Figure~\ref{fig:hero}):
(1)~in \textbf{open-loop prediction (Law~1)}, representation averaging exposes nonlinear predictor curvature and off-manifold distortion in mismatched regimes (amplified in late transformer blocks and focused onto moving objects), whereas behavior-space aggregation keeps every forward pass on valid clips and captures variance reduction ($-\Var_w$); and
(2)~in \textbf{closed-loop model-predictive control (MPC, Law~2)}, averaging trajectories \emph{before} scoring quadratic goal costs inside Cross-Entropy Method (CEM) planning drops predictive variance across hypotheses, inviting planners to exploit disagreement instead of hedging against it.

Guided by Laws~1 and~2, we introduce \textbf{\orbit{}}, a training-free, zero-backpropagation inference and planning framework using \textbf{Generalized Gibbs Weighting with Iterative Reliability Reweighting}. From frozen forward passes over unlabeled clips, \orbit{} scores cross-clip leave-one-out cross-validation (LOOCV) rollout consistency, applies scale-bounded normalization, and runs two reliability reweighting updates. Operating purely in trajectory space with no explicit physics vectors, \orbit{} applies natively to token-conditioned, prefix-conditioned, and Joint-Embedding Predictive Architecture (JEPA) world models.

\paragraph{Contributions.}
\begin{enumerate}[leftmargin=1.25em,itemsep=0pt,topsep=0pt]
  \item \textbf{Two Structural Principles:} Empirical validation of classical squared-error bias-variance consequences in frozen world models: behavior-space variance reduction vs.\ latent distortion (Law~1), and expected-cost variance penalization vs.\ mean-trajectory exploitation in CEM planning (Law~2).
  \item \textbf{Mechanistic \& Projection Audit:} Four diagnostic probes ($\mathrm{PR}\,{=}\,1.1\text{--}2.3$, Blocks~5--6 amplification $2.5\text{--}5.4\times$, $92\times$ post-bounce jump, $3.9\text{--}12.7\times$ moving-object focus) plus a manifold-projection intervention showing geometry contributes under mismatch while ensembling and reliability weighting drive the dominant gains.
  \item \textbf{Unified \orbit{} Framework:} A tuning-free, zero-backpropagation inference and planning framework ($T{=}2, \beta{=}1$) synthesizing scale-bounded LOOCV, iterative reliability reweighting, and expected-cost planning, with empirically characterized majority-consistency operating assumptions.
  \item \textbf{Comprehensive Validation:} Across four 2D/3D domains, three architectures, 5-seed trials, random and coherent contamination, OOD extrapolation, kinematic audits, and $N{=}600$ paired MPC episodes, \orbit{} beats all non-oracle baselines (Holm-Bonferroni $p_{\text{HB}} \le 0.028$) and is competitive with a privileged oracle without simulator parameters.
\end{enumerate}

\section{Related Work}
\label{sec:related}

\paragraph{Action-Conditioned and Latent World Models.}
World models predict future states conditioned on actions for visual simulation, zero-shot planning, and future imagined policy learning~\citep{ha2018worldmodels,hafner2020dreamer,hafner2025dreamerv3,hansen2024tdmpc2,yang2024unisim,bruce2024genie,liao2026supermimic}. In parallel, Joint-Embedding Predictive Architectures (JEPA)~\citep{assran2023ijepa,bardes2024vjepa,assran2025vjepa2} predict dynamics in abstract visual feature space without pixel reconstruction: DINO-WM~\citep{zhou2024dinowm} plans over frozen DINOv2 patches~\citep{caron2021dino,oquab2024dinov2}, TS-WM~\citep{wang2026temporalstraightening} straightens latent trajectories, LeWorldModel (LeWM)~\citep{maes2026leworldmodel} applies isotropic Gaussian regularization, and physically grounded JEPA aligns latent transitions with kinematics~\citep{liu2026physicallygrounded}. Most closely related, PhysiCalWorld~\citep{luo2026physicalworld} equips frozen world models with single-clip physics tokens or visual prefixes; \orbit{} is orthogonal to pretraining and upgrades frozen in-context world models at test time.

\paragraph{Online System Identification, Test-Time Adaptation, Uncertainty, and Interpretability.}
Prior adaptation spans online system identification with privileged parameters~\citep{yu2017uposi,kumar2021rma}, episodic meta-RL~\citep{nagabandi2019learning,rakelly2019pearl}, and gradient-based test-time adaptation (TTT~\citep{sun2020ttt}, Tent~\citep{wang2021tent}, PAD~\citep{hansen2021pad}, TTO~\citep{luo2026physicalworld}), which require backpropagation through rollouts and explicit latent vectors. To curb model exploitation in CEM~\citep{deboer2005cem}, ensemble planners (PETS~\citep{chua2018pets}, MBPO~\citep{janner2019mbpo}, MOPO~\citep{yu2020mopo}, MOReL~\citep{kidambi2020morel}) train multiple dynamics networks, whereas \orbit{} induces a multi-hypothesis ensemble from \emph{one frozen} model. Building on latent curvature~\citep{arvanitidis2018latent} and transformer forensics~\citep{li2023othellogpt,darcet2024registers}, we provide a layer-wise, temporal, spatial, and causal audit of test-time physics calibration.

\section{Problem Formulation, Mechanistic Probes, and Governing Laws}
\label{sec:laws}

\paragraph{Problem Formulation and Notation.}
Let $f_\theta$ be a frozen, action-conditioned visual world model trained offline across environments spanning hidden physical parameters $\psi$. At test time under unseen physics $\psi^\star$, the agent receives an unlabeled pool $\mathcal{C} = \{c_1, \dots, c_M\}$ of $M$ short clips $c_i = (o_{1:T_c}^{(i)}, a_{1:T_c-1}^{(i)})$, of which a fraction $\epsilon \in [0, 1)$ may come from mismatched physics $\psi \neq \psi^\star$. Conditioned on $c_i$ via a physics encoder $z_i = E_\phi(c_i) \in \R^d$ or raw visual prefixes (no vector $z_i$), $f_\theta$ maps initial state $s_t$ and $H$-step actions $a_{t:t+H-1}$ to an imagined trajectory $\hat{s}_{t+1:t+H}^{(i)} = f_\theta(s_t, a_{t:t+H-1}; c_i) \in \R^D$. Let $\M = \{E_\phi(c) : c \in \mathcal{D}_{\text{phys}}\} \subset \R^d$ and $\Delta^{M-1}$ be the simplex. Without updating $\theta$ or observing $\psi^\star$, we aim to (1)~predict accurate open-loop rollouts and (2)~plan reliable closed-loop actions toward goals $g \in \R^D$.

\paragraph{Mechanistic Diagnostics.}
We probe frozen dynamics transformers via four diagnostics (Section~\ref{sec:mech_interp}):
(1)~\emph{Geometry}: Participation Ratio $\mathrm{PR} = (\sum_k \lambda_k)^2 / \sum_k \lambda_k^2$ and $k$-NN geodesic distortion on $\M$;
(2)~\emph{Chord Intervention}: comparing latent chords $f_\theta(s_t, a; (1{-}\alpha)z_a + \alpha z_b)$ against behavior chords $(1{-}\alpha)f_\theta(s_t, a; c_a) + \alpha f_\theta(s_t, a; c_b)$ for same-physics clips;
(3)~\emph{Layer/Temporal Tracing}: hidden-state Jensen gap $\Delta_{\mathrm{J}}^{(\ell)} = \|h_\ell(\bar{z}) - \frac{1}{M}\sum_i h_\ell(z_i)\|_2^2$ across blocks $\ell$ and steps $t$; and
(4)~\emph{Spatial Attribution}: patchwise gap inside vs.\ outside U-Net foreground object masks, plus a causal manifold-projection intervention onto a disjoint training library.

\paragraph{Two Structural Principles from Squared-Error Decomposition.}
For any convex weights $w \in \Delta^{M-1}$ over on-manifold clips $\{c_i\}_{i=1}^M$ with Euclidean latent average $\bar{z}_w = \sum_i w_i z_i$, applying the standard Hilbert-space bias-variance decomposition to frozen context-conditioned rollouts yields two exact identities (derivations in Appendix~\ref{app:proofs}) whose empirical consequences govern test-time calibration and planning:

\begin{proposition}[Law 1: Behavior-Space Variance Reduction vs.\ Latent Distortion]
\label{prop:law1}
Let $s^\star \in \R^D$ be the true future latent trajectory, $\hat{s}_{\mathrm{beh}} = \sum_{i=1}^M w_i f_\theta(s_t, a; c_i)$ the behavior-space average, and $\hat{s}_{\mathrm{rep}} = f_\theta(s_t, a; \bar{z}_w)$ the latent-averaging prediction. Then:
\begin{equation}
  \big\|\hat{s}_{\mathrm{beh}} - s^\star\big\|_2^2 \;=\; \sum_{i=1}^M w_i \big\|f_\theta(s_t, a; c_i) - s^\star\big\|_2^2 \;-\; \underbrace{\sum_{i=1}^M w_i \big\|f_\theta(s_t, a; c_i) - \hat{s}_{\mathrm{beh}}\big\|_2^2}_{\Var_w(f_\theta) \;>\; 0},
  \label{eq:law1_var}
\end{equation}
strictly reducing mean squared error (MSE) below expected single-clip error while keeping every forward pass on valid clips and requiring no explicit physics vector. Comparing latent averaging against behavior averaging gives $\|\hat{s}_{\mathrm{rep}} - s^\star\|_2^2 - \|\hat{s}_{\mathrm{beh}} - s^\star\|_2^2 = \Delta_{\mathrm{J}}(w) + 2\langle \delta,\, \hat{s}_{\mathrm{beh}} - s^\star \rangle$, where $\delta = \hat{s}_{\mathrm{rep}} - \hat{s}_{\mathrm{beh}}$ and $\Delta_{\mathrm{J}}(w) = \|\delta\|_2^2$ is the Jensen gap.
\end{proposition}

\begin{theorem}[Law 2: Variance Penalty of Expected-Cost Planning]
\label{thm:law2}
For any candidate action sequence $a$, goal latent $g \in \R^D$, and weights $w$ over clips $\{c_i\}_{i=1}^m$, scoring each clip's goal cost \emph{before} averaging ($J_{\mathrm{cost}}$) versus averaging trajectories \emph{before} scoring ($J_{\mathrm{traj}}$) satisfies:
\begin{equation}
  \underbrace{\E_{i \sim w}\!\Big[\big\|f_\theta(a; c_i) - g\big\|_2^2\Big]}_{J_{\mathrm{cost}}(a)\;(\text{Expected-Cost Planning})}
  \;=\;
  \underbrace{\Big\|\E_{i \sim w}\!\big[f_\theta(a; c_i)\big] - g\Big\|_2^2}_{J_{\mathrm{traj}}(a)\;(\text{Mean-Trajectory Planning})}
  \;+\;
  \underbrace{\sum_{i=1}^m w_i \Big\|f_\theta(a; c_i) - \E_w[f_\theta(a; c)]\Big\|_2^2}_{\Var_{i \sim w}(f_\theta(a; c_i)) \;\ge\; 0}.
  \label{eq:law2}
\end{equation}
\end{theorem}

\paragraph{Theoretical Scope vs.\ Empirical Findings.}
Both identities follow directly from squared-error bias-variance algebra rather than claiming novel abstract theorems; our scientific contribution lies in establishing their practical impact inside frozen world models. In Proposition~\ref{prop:law1}, because the cross-term $2\langle \delta, \hat{s}_{\mathrm{beh}} - s^\star \rangle$ can in principle be negative, latent averaging is not universally dominated mathematically; dominance depends empirically on predictor nonlinearity, off-manifold drift, and variance reduction (tested causally in Section~\ref{sec:mech_interp}). Likewise, Theorem~\ref{thm:law2} shows that minimizing $J_{\mathrm{traj}}(a)$ drops $\Var_w(f_\theta(a; c_i))$ and allows CEM to exploit hypothesis disagreement, whereas minimizing $J_{\mathrm{cost}}(a)$ penalizes disagreement; because agreeing hypotheses can still share systematic bias, accurate reliability weights $w$ remain essential.

\section{The \orbit{} Methodology}
\label{sec:method}

\paragraph{Framework Positioning.}
\orbit{} synthesizes established statistical building blocks (cross-validation, bounded M-estimation, exponential loss weighting, iterative robust reweighting, and expected-cost planning) into one \textbf{zero-backpropagation, trajectory-space inference and planning framework for frozen world models}. Unlike latent averaging, gradient TTO (requiring rollouts backprop and $z_{\text{phy}}$), or PETS-style multi-network ensembles, \orbit{} induces a calibrated multi-hypothesis ensemble from a \emph{single frozen} model using unlabeled clips (Algorithm~\ref{alg:orbit}, Appendix~\ref{app:proofs}).

\paragraph{Component 1: Cross-Clip LOOCV Rollout Matrix.}
Each unlabeled clip $c_j \in \mathcal{C}$ supplies an initial history $c_j^{\text{init}}$, actions $a_j$, and future latents $c_j^{\text{fut}}$. Frozen forward passes yield the pairwise leave-one-out rollout error matrix:
\begin{equation}
  L_{ij} = \big\| f_\theta(c_j^{\text{init}}, a_j;\, c_i) - c_j^{\text{fut}} \big\|_2^2, \qquad i \neq j.
  \label{eq:loocv_mat}
\end{equation}
Averaging raw errors $L_{ij}$ breaks under heteroscedasticity and mismatch because turbulent or corrupted targets span orders of magnitude in squared error and receive uniform evaluation weight, polluting clean rankings.

\paragraph{Component 2: Scale-Bounded, Median-Floored Normalization.}
We bound outlier leverage with zero extra rollouts by mapping every pairwise error smoothly into $[0, 1)$:
\begin{equation}
  \tilde{L}_{ij} = \frac{L_{ij}}{L_{ij} + \max\!\big(m_j,\, 0.5\,\bar{m}\big)},
  \qquad
  m_j = \operatorname{median}_{k \neq j} L_{kj},
  \quad
  \bar{m} = \operatorname{median}_{j} m_j.
  \label{eq:cauchy_floor}
\end{equation}
Dividing by $L_{ij} + m_j$ normalizes target $j$ to its median scale $m_j$ and caps spikes below $1$, while the floor $0.5\,\bar{m}$ prevents nearly static clips ($m_j \approx 0$) from amplifying numerical noise.

\paragraph{Component 3: Generalized Gibbs Weighting with Iterative Reliability Reweighting.}
Following generalized loss-based Bayesian updating~\citep{bissiri2016general} without assuming a parametric generative likelihood, we perform generalized Gibbs weighting with $T{=}2$ iterative reliability reweighting updates from $r_j^{(0)} = 1/M$:
\begin{equation}
  S_i^{(t)} = \frac{\sum_{j \neq i} r_j^{(t-1)} \tilde{L}_{ij}}{\sum_{j \neq i} r_j^{(t-1)}},
  \qquad
  w_i^{(t)} = \frac{\exp\!\big(-\beta\,\hat{S}_i^{(t)}\big)}{\sum_{k=1}^M \exp\!\big(-\beta\,\hat{S}_k^{(t)}\big)},
  \qquad
  r^{(t)} = w^{(t)},
  \label{eq:gibbs_em}
\end{equation}
where $\hat{S}_i^{(t)} = (S_i^{(t)} - \min_k S_k^{(t)}) / \max(\mathrm{std}(S^{(t)}), 10^{-6})$ standardizes dispersion so default $\beta{=}1$ transfers untuned. Step $t{=}1$ downweights mismatched clips; step $t{=}2$ sets $r^{(1)} = w^{(1)}$ to purge corrupted targets from $S_i^{(2)}$ without over-sharpening ($T \ge 5$). \textbf{Empirical Operating Assumption:} Unsupervised consistency assumes in-regime clips remain more mutually consistent in aggregate than any competing wrong regime; while $\epsilon < 0.5$ is a natural tie boundary between equally predictable regimes, practical breakdown depends on the relative internal consistency of competing clusters rather than a formal guarantee (probed across $\epsilon \in [17\%, 67\%]$ and adversarial-easy pools in Section~\ref{sec:open_loop} and Appendix~\ref{app:rebuttal_diag}).

\paragraph{Component 4: Execution Modes and Complexity.}
One weighting $w = w^{(T)}$ drives \textbf{\orbitroll{}} ($\sum_i w_i f_\theta(s_t, a_{t:H}; c_i)$, Law~1), \textbf{\orbitsel{}} ($m{=}1$ top clip, crisp single-trajectory kinematics at $1\times$ cost), and \textbf{\orbitplan{}} (top-$m$ clips $\mathcal{S}_m$, default $m{=}5$, minimizing $\sum_{i \in \mathcal{S}_m} \tilde{w}_i \|f_\theta(a; c_i) - g\|_2^2$ inside CEM, Law~2). For zero-calibration latency, \textbf{\orbittrim{}} uses $\alpha{=}0.2$ coordinatewise trimmed averaging across the $M$ rollouts. Phase~1 runs once per scene in $M(M{-}1)$ parallel forward passes ($2.1\text{--}3.0\,\text{s}$ on A100 for $M{=}12$); Eqs.~\eqref{eq:cauchy_floor}--\eqref{eq:gibbs_em} take $<0.1\,\text{ms}$.

\section{Experiments}
\label{sec:experiments}

\subsection{Experimental Setup: Datasets, Architectures, Baselines, and Metrics}
\label{sec:setup}

\paragraph{Datasets, Architectures, Baselines, and Metrics.}
We evaluate on all five benchmarks of PhysiCalWorld~\citep{luo2026physicalworld} using unmodified public datasets and frozen checkpoints: \textbf{Reacher (2D)} (unseen damping), \textbf{Push-T (2D)} (shifted center of mass), \textbf{FetchSlide (3D)} (mass, friction, drag), \textbf{BeerPong (3D)} (restitution), and \textbf{Six-Bin OOD Reacher} ($45$ unseen ID and $45$ unseen OOD damping regimes spanning $[0.0, 0.030]$). Open-loop suites test all $G{=}15$ unseen validation groups/domain ($M{=}12$ clips, 12 frames) under \textbf{Clean}, \textbf{33\% Random Contamination}, \textbf{Coherent/Adversarial-Easy Contamination} ($\epsilon \in [17\%, 67\%]$), pool scaling ($M \in \{3, 6, 10\}$), and $20\%/40\%$ corruption (Appendix~\ref{app:efficiency}). Closed-loop MPC uses the official CEM planner over $N{=}75$ paired targets/domain/regime ($N{=}600$/method) plus High-OOD Bins~4+5 ($N{=}30$) and Extreme Bin~5 ($N{=}15$).

We test three frozen backbones: \textbf{Token-Conditioned} (DINO-WM with $z_{\text{phy}}$), \textbf{Prefix-Conditioned} (visual prefixes, no $z_{\text{phy}}$), and \textbf{JEPA-AdaLN} (LeWM-PW / TC-LeWM-PW), plus six literature checkpoints in Appendix~\ref{app:lit}. Baselines span No-Context DINO-WM, Random Clip, Latent Medoid ($1\times$ and $5\times$ compute-matched CEM), Latent Averaging ($\bar{z}$), Latent Median, Behavior Medoid, Single-Clip LOOCV ($\beta \to \infty$), Gradient TTO (20 Adam steps + 16-config $\mathrm{lr}\times L_2$ grid), Uniform Behavior Mean ($\beta{=}0$), Mean-Trajectory Ensemble ($5\times$, violating Law~2), Unweighted Cost Ensemble ($5\times$, no reweighting), and a \textbf{Privileged Physics Oracle} (learned predictor given true $\psi^\star$). Metrics cover Rollout Latent MSE, Pixel MSE, U-Net Seg-IoU, decoded centroid/area/ghosting kinematics, Spearman $\Var_w$ error-association, R1/R3 task success (official Push-T block-overlap), physical error, 5-seed $\mu \pm \sigma$, paired Wilcoxon, Holm-Bonferroni McNemar and 60-group clustered Wilcoxon tests, and synchronized A100 CUDA latencies.

\subsection{Mechanistic Diagnostics and Manifold-Projection Audit}
\label{sec:mech_interp}

\begin{figure}[t]
  \centering
  \includegraphics[width=0.71\linewidth]{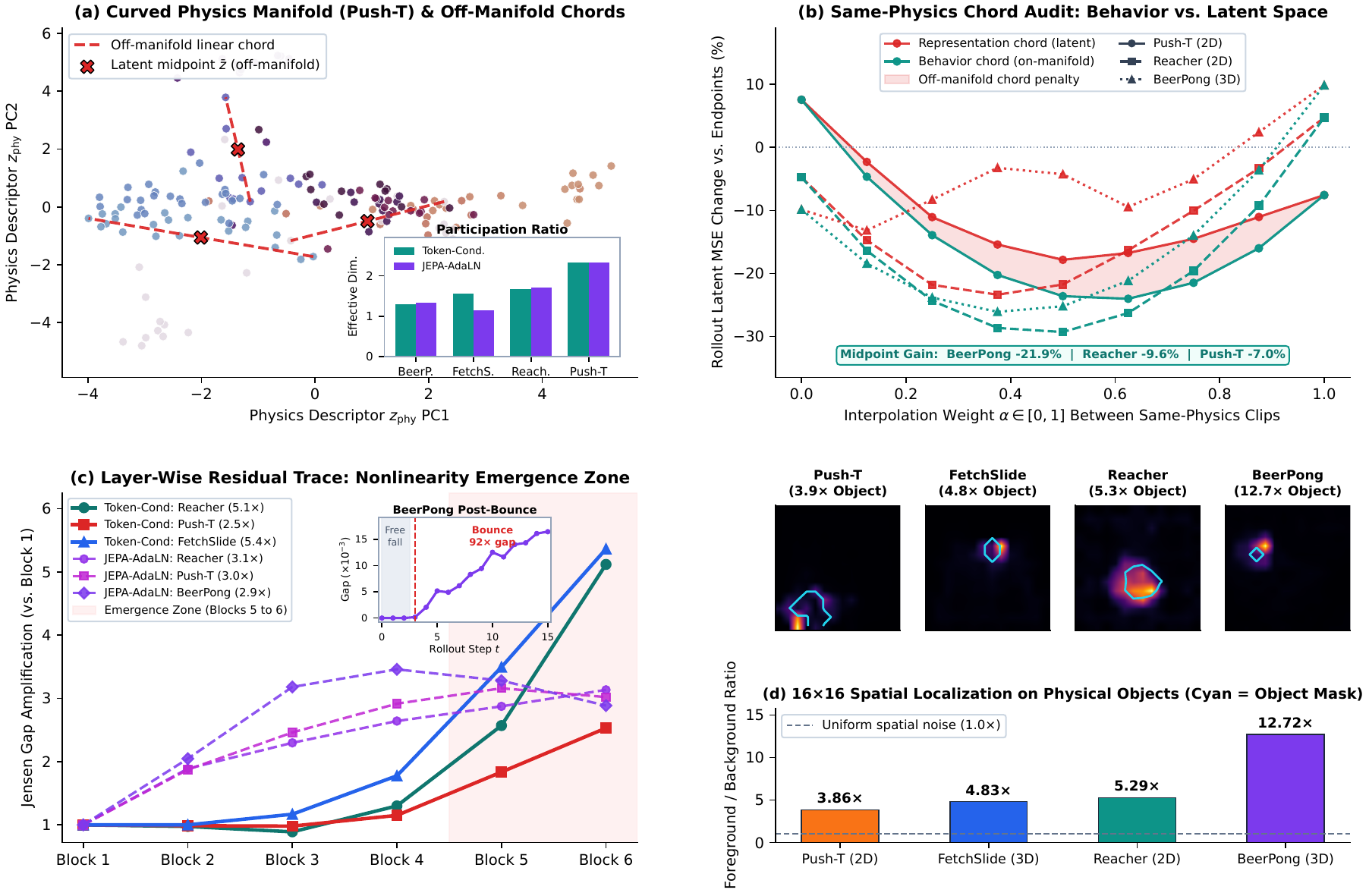}
  \caption{\textbf{Mechanistic diagnostics of test-time physics calibration.} \textbf{(a)}~Push-T $z_{\text{phy}}$ forms a curved structure $\M$ with architecture-invariant $\mathrm{PR}$ across Token-Cond.\ and JEPA-AdaLN (inset). \textbf{(b)}~Same-physics behavior chords beat latent chords by $-7.0\%$ to $-21.9\%$ at $\alpha{=}0.5$. \textbf{(c)}~Blocks~5--6 amplify the gap $2.5\text{--}5.4\times$ with a $92\times$ BeerPong post-bounce jump (inset). \textbf{(d)}~$16\times 16$ spatial maps with U-Net masks (cyan) show $3.9\text{--}12.7\times$ moving-object focus.}
  \label{fig:mech}
\end{figure}

Figure~\ref{fig:mech} diagnoses where input- vs.\ output-space discrepancies arise inside frozen dynamics transformers. Across all four domains, $z_{\text{phy}}$ exhibits low effective dimension mirroring physical degrees of freedom across Token-Conditioned and JEPA-AdaLN backbones: BeerPong ($\mathrm{PR}{=}1.30$ vs.\ $1.34$), FetchSlide ($1.56$ vs.\ $1.14$), Reacher ($1.67$ vs.\ $1.71$), and Push-T ($2.33$ vs.\ $2.32$), with $k$-NN geodesic distortion of $1.13\text{--}1.26\times$. Same-physics chord interventions (Figure~\ref{fig:mech}(b)) confirm behavior chords beat latent chords at $\alpha{=}0.5$ by $-21.9\%$ (BeerPong), $-9.6\%$ (Reacher), $-7.0\%$ (Push-T), and $-1.2\%$ (FetchSlide). Residual tracing (Figure~\ref{fig:mech}(c)) shows Token-Conditioned Blocks~1--3 remain nearly linear before Blocks~5--6 amplify the gap $2.53\times$ (Push-T), $5.12\times$ (Reacher), and $5.36\times$ (FetchSlide), while JEPA-AdaLN builds curvature smoothly ($2.9\text{--}3.1\times$); temporally, BeerPong shows zero pre-bounce gap ($t \le 2$) before surging $92\times$ upon impact ($t{=}3$). U-Net object masks (Figure~\ref{fig:mech}(d)) show this gap concentrates on moving objects at $3.86\times\text{--}12.72\times$ background intensity.

\paragraph{Manifold-Projection Intervention (Geometry vs.\ Ensembling and Weighting).}
To test whether manifold distance alone explains error, we project $\bar{z}$ onto a disjoint 300-clip training library $\mathcal{Z}_{\text{ref}}$ via nearest-neighbor projection $\Pi_{\M}(\bar{z})$ vs.\ equal-norm steps \emph{away} from $\M$ (Appendix~\ref{app:rebuttal_diag}, Figure~\ref{fig:rebuttal_app}(a), Table~\ref{tab:expA}). Under 33\% contamination, projection improves Reacher ($+3.0\%$) and Push-T ($+1.8\%$), is neutral on BeerPong ($+0.1\%$), and hurts FetchSlide ($-4.9\%$), while stepping away hurts three domains ($-3.6\%, -1.9\%, -0.7\%$). On clean pools, projection yields $\le 0\%$ ($-4.2\%$ to $+0.0\%$), whereas \orbitroll{} cuts MSE by $+10.6\%\text{--}19.7\%$ below both $\bar{z}$ and $\Pi_{\M}(\bar{z})$. Because finite-library projection alters proximity, regime alignment, and informativeness simultaneously, it does not isolate geometry alone; rather, manifold distortion contributes under mismatch in some regimes, while behavior-space variance reduction ($-\Var_w$) and reliability weighting drive most of \orbit{}'s gains.

\subsection{Open-Loop Calibration, Component Ablation, and Cross-Architecture Generality}
\label{sec:open_loop}

\begin{figure}[t]
  \centering
  \includegraphics[width=0.84\linewidth]{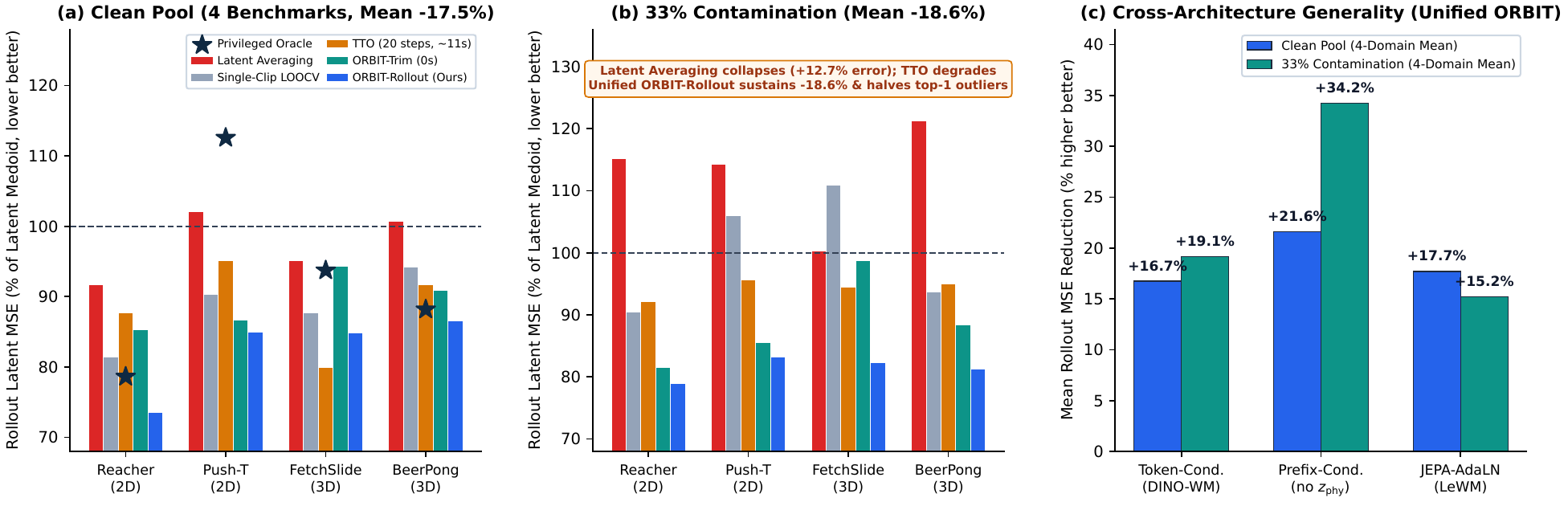}
  \caption{\textbf{Open-loop calibration across four domains, 33\% contamination, and three architectures.} \textbf{(a)}~Clean pools: \orbitroll{} cuts MSE by $17.5\%$, outperforming Latent Avg., 20-step TTO (aggregate), and Oracle. \textbf{(b)}~33\% contamination: Latent Avg.\ degrades ($-12.7\%$) while \orbitroll{} reaches $+18.6\%$. \textbf{(c)}~Unified \orbitroll{} transfers across Token-Cond., Prefix-Cond.\ (no $z_{\text{phy}}$), and JEPA-AdaLN.}
  \label{fig:open_loop}
\end{figure}

\begin{table}[t]
  \caption{\textbf{Open-loop rollout latent MSE ($\downarrow$) on Clean and 33\%-Contaminated pools (Token-Conditioned backbone).} Bold marks best non-oracle method. Full 9-checkpoint, Pixel MSE, Seg-IoU, and per-backbone tables appear in Appendix~\ref{app:lit}.}
  \label{tab:open_loop_main}
  \centering
  \resizebox{\linewidth}{!}{%
  \begin{tabular}{lccccr}
    \toprule
    \textbf{Method} & \textbf{Reacher (2D)} & \textbf{Push-T (2D)} & \textbf{FetchSlide (3D)} & \textbf{BeerPong (3D)} & \textbf{Mean Gain} \\
    \midrule
    \multicolumn{6}{l}{\textit{Clean Context Pool ($M{=}12$ unlabeled in-regime clips)}} \\
    Privileged Physics (\textit{Oracle}) & $0.1333$ & $0.2218$ & $0.0302$ & $0.0795$ & $+7.3\%$ \\
    Latent Medoid ($1\times$ reference) & $0.1709$ & $0.2030$ & $0.0317$ & $0.0899$ & $0.0\%$ \\
    Latent Averaging & $0.1567$ & $0.2072$ & $0.0301$ & $0.0906$ & $+2.6\%$ \\
    Single-Clip LOOCV ($\beta \to \infty$) & $0.1392$ & $0.1834$ & $0.0278$ & $0.0847$ & $+11.6\%$ \\
    Gradient TTO (20 Adam steps, $\sim\!11\,\text{s}$) & $0.1499$ & $0.1932$ & $\mathbf{0.0253}$ & $0.0824$ & $+11.4\%$ \\
    \orbittrim{} (Ours, $0\,\text{s}$ adapt) & $0.1458$ & $0.1760$ & $0.0299$ & $0.0817$ & $+10.7\%$ \\
    Uniform Behavior Mean ($\beta{=}0$) & $0.1359$ & $0.1728$ & $0.0287$ & $0.0780$ & $+14.5\%$ \\
    \textbf{\orbitroll{} (Ours, $T{=}2, \beta{=}1$)} & $\mathbf{0.1256}$ & $\mathbf{0.1725}$ & $0.0269$ & $\mathbf{0.0778}$ & $\mathbf{+17.5\%}$ \\
    \midrule
    \multicolumn{6}{l}{\textit{33\% Wrong-Physics Contamination ($8$ clean $+ 4$ mismatched-physics clips)}} \\
    Latent Medoid ($1\times$ reference) & $0.1677$ & $0.2048$ & $0.0329$ & $0.0959$ & $0.0\%$ \\
    Latent Averaging & $0.2050$ & $0.2365$ & $0.0304$ & $0.1171$ & $-12.7\%$ \\
    Single-Clip LOOCV ($\beta \to \infty$) & $0.1609$ & $0.2195$ & $0.0336$ & $0.0904$ & $-0.2\%$ \\
    Gradient TTO (20 Adam steps, $\sim\!11\,\text{s}$) & $0.1640$ & $0.1981$ & $0.0286$ & $0.0916$ & $+5.7\%$ \\
    \orbittrim{} (Ours, $0\,\text{s}$ adapt) & $0.1452$ & $0.1770$ & $0.0299$ & $0.0853$ & $+11.5\%$ \\
    Uniform Behavior Mean ($\beta{=}0$) & $0.1504$ & $0.1823$ & $0.0300$ & $0.0818$ & $+11.3\%$ \\
    \textbf{\orbitroll{} (Ours, $T{=}2, \beta{=}1$)} & $\mathbf{0.1324}$ & $\mathbf{0.1705}$ & $\mathbf{0.0271}$ & $\mathbf{0.0779}$ & $\mathbf{+18.6\%}$ \\
    \bottomrule
  \end{tabular}}
\end{table}

Table~\ref{tab:open_loop_main} and Figure~\ref{fig:open_loop} summarize open-loop performance. On clean pools, \orbitroll{} cuts latent MSE by \textbf{$17.5\%$} over Latent Medoid and outperforms the Privileged Oracle on every domain, whereas Latent Averaging gains $+2.6\%$ and 20-step TTO trails on the 4-domain aggregate ($+11.4\%$, though TTO edges \orbitroll{} on clean FetchSlide). Under 33\% contamination, Latent Averaging degrades ($-12.7\%$), Single-Clip LOOCV drops to $-0.2\%$, and TTO falls to $+5.7\%$, while \orbitroll{} achieves \textbf{$+18.6\%$} relative gain (reflecting a degraded Medoid baseline under mismatch; absolute clean MSE stays lower or equal, e.g.\ Reacher $0.1256$ vs.\ $0.1324$). Decoded RGB Pixel MSE drops $8.0\%\text{--}14.5\%$ (Clean) and $8.8\%\text{--}17.0\%$ (Contam) with $+1.2\text{--}3.8$~pp higher U-Net Seg-IoU (Appendix~\ref{app:lit}).

Dissecting Eqs.~\eqref{eq:cauchy_floor}--\eqref{eq:gibbs_em} under 33\% contamination (Appendix Table~\ref{tab:component_ablation}) separates ensemble vs.\ weighting gains: Uniform Mean yields $+11.3\%$, raw LOOCV adds $+4.7$~pp ($+16.0\%$, $16.7\%$ top-1 outlier), and \textbf{Full \orbit{} ($T{=}2$)} reaches $+18.6\%$ while halving top-1 outliers to \textbf{$8.3\%$} ($T{=}5$ over-sharpens to $+17.8\%$). Against established robust aggregators and loss-weighted ensembles across Clean, Random-33\%, Coherent-33\%, and Adv.-Easy-33\% pools (Appendix Table~\ref{tab:w3_ensembles}), \orbitroll{} wins all four regimes ($+18.1\%$ mean vs.\ $+9.0\%$ Coord.\ Median, $+12.0\%$ Geom.\ Median, $+12.9\%$ Huber, $+13.7\%$ Top-5, $+14.4\%$ Inv.-MSE, $+15.6\%$ Raw Hedge), peaking under coherent mismatch ($+17.1\%$ vs.\ $+10.9\%$ Hedge, $+11.7\%$ Huber, $+8.6\%$ Uniform). Across architectures (Figure~\ref{fig:open_loop}(c), Appendix Table~\ref{tab:cross_arch_app}), \orbitroll{} gains $+16.7\% / +19.1\%$ on Token-Cond.\ ($p \le 0.0012$), $+21.6\% / +34.2\%$ on Prefix-Cond.\ (120/120 wins, $p{=}6.1\times 10^{-5}$, where Latent Avg./TTO are undefined), and $+17.7\% / +15.2\%$ on JEPA-AdaLN ($-0.2\%$ on contaminated FetchSlide).

\paragraph{Coherent Contamination, Uncertainty Proxy, and Decoded Physical Consistency.}
Three audits probe \orbit{}'s boundaries (Appendix~\ref{app:rebuttal_diag}, Figure~\ref{fig:rebuttal_app}, Tables~\ref{tab:expB}--\ref{tab:expD}):
(1)~\emph{Coherent \& Adv.-Easy Contamination}: against one coherent wrong regime, \orbitroll{} sustains $+16.8\%$ ($\epsilon{=}17\%$), $+17.0\%$ ($\epsilon{=}33\%$, wrong mass $15.8\%$, beating Latent Avg.\ $-20.6\%$ and raw LOOCV $+13.8\%$ on 4/4 domains), and $+17.5\%$ on the \emph{single easiest} wrong regime; near/above $\epsilon{=}50\%$, wrong mass rises to $47.8\%$ ($50\%$) and $83.7\%$ ($67\%$), supporting the majority-consistency operating assumption.
(2)~\emph{Uncertainty Proxy}: Spearman $\rho$ tests monotonic error association rather than calibrated magnitudes; per-step $\Var_w$ correlates with step MSE on 4/4 domains ($\rho \in [0.46, 0.65], p < 10^{-10}$, though horizon-confounded), while cleaner cross-query $\rho$ stays positive on 3/4 domains (Push-T $0.45$, BeerPong $0.39$, Reacher $0.38$, $p \le 1.2\times 10^{-6}$, Q4/Q1 $1.37\text{--}2.28\times$) and flat on FetchSlide ($-0.01$, puck $<2\%$ of pixels).
(3)~\emph{Kinematic Consistency}: across 300 decoded trajectories, \orbitsel{} cuts centroid error $14.4\%\text{--}15.8\%$ on Reacher/Push-T/FetchSlide ($0.8\%$ BeerPong) and \orbitroll{} cuts it $5.7\%\text{--}23.9\%$ ($23.9\%$ BeerPong, $15.9\%$ FetchSlide); trajectory averaging slightly widens area error ($1.1\% \to 2.8\%$ Reacher, $0.8\% \to 2.2\%$ Push-T) and ghosting ($8.4\% \to 10.8\%$ Push-T) vs.\ \orbitsel{}, separating conditioning-space validity from trajectory-space realizability.

\subsection{Closed-Loop Model-Predictive Control and Law~2 Verification}
\label{sec:closed_loop}

\begin{figure}[t]
  \centering
  \includegraphics[width=0.78\linewidth]{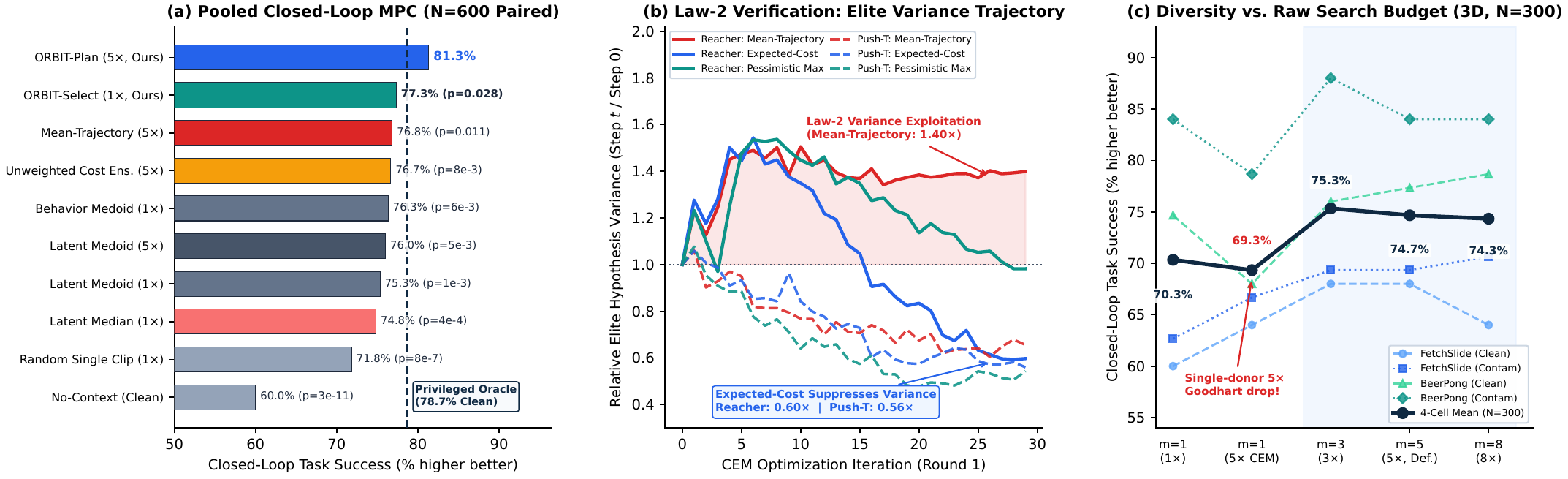}
  \caption{\textbf{Closed-loop CEM planning ($N{=}600$ paired), Law-2 verification, and ensemble size.} \textbf{(a)}~\orbitplan{} ($5\times$) reaches \textbf{$81.3\%$}, beating all nine non-oracle methods (Holm-Bonferroni $p_{\text{HB}} \le 0.028$) and achieving competitive performance with the $78.7\%$ Oracle ($p{=}0.512$, NS). \textbf{(b)}~Mean-Trajectory inflates elite variance to $1.40\times$ vs.\ Expected-Cost at $0.56\text{--}0.60\times$. \textbf{(c)}~Giving one clip $5\times$ CEM drops 3D success ($70.3\% \to 69.3\%$), whereas $m \in \{3, 5, 8\}$ clips reach $74.3\%\text{--}75.3\%$.}
  \label{fig:mpc}
\end{figure}

\begin{table}[t]
  \caption{\textbf{Closed-loop CEM MPC task success ($\uparrow$) and physical error ($\downarrow$) across all four domains ($N{=}600$ paired episodes/method).} Exact paired McNemar $p$-values compare \orbitplan{} ($5\times$) against each method over pooled $N{=}600$ ($N{=}300$ Clean for context-free baselines); Holm-Bonferroni and 60-group clustered Wilcoxon $p$-values appear in Appendix Table~\ref{tab:mpc_stats}.}
  \label{tab:mpc_main}
  \centering
  \resizebox{\linewidth}{!}{%
  \begin{tabular}{lccccccr}
    \toprule
    \textbf{Method} & \textbf{Comp.} & \textbf{Reacher (R1/R3)} & \textbf{Push-T (2D)} & \textbf{FetchSlide (3D)} & \textbf{BeerPong (3D)} & \textbf{Mean (R1/R3)} & \textbf{McNemar $p$} \\
    \midrule
    \multicolumn{8}{l}{\textit{Clean Context Pool ($N{=}300$ episodes: $75$ targets per domain)}} \\
    No-Context World Model & $1\times$ & $54.7\% / 86.7\%$ & $66.7\%$ & $41.3\%$ / $7.47\,\text{cm}$ & $45.3\%$ / $41.1\,\text{cm}$ & $49.7\% / 60.0\%$ & $3.3\times 10^{-11}$ \\
    Random Single Clip & $1\times$ & $73.3\% / 94.7\%$ & $72.0\%$ & $54.7\%$ / $3.43\,\text{cm}$ & $81.3\%$ / $19.9\,\text{cm}$ & $69.3\% / 75.7\%$ & $\cdot$ \\
    Latent Median (off-manifold) & $1\times$ & $74.7\% / 97.3\%$ & $74.7\%$ & $60.0\%$ / $3.13\,\text{cm}$ & $66.7\%$ / $24.0\,\text{cm}$ & $67.7\% / 74.7\%$ & $\cdot$ \\
    Latent Medoid ($1\times$) & $1\times$ & $73.3\% / 96.0\%$ & $73.3\%$ & $61.3\%$ / $3.52\,\text{cm}$ & $78.7\%$ / $19.8\,\text{cm}$ & $71.3\% / 77.3\%$ & $\cdot$ \\
    Latent Medoid ($5\times$ matched) & $5\times$ & $69.3\% / 93.3\%$ & $72.0\%$ & $58.7\%$ / $3.10\,\text{cm}$ & $77.3\%$ / $19.6\,\text{cm}$ & $67.3\% / 75.3\%$ & $\cdot$ \\
    Behavior Medoid ($1\times$) & $1\times$ & $73.3\% / 96.0\%$ & $76.0\%$ & $64.0\%$ / $2.98\,\text{cm}$ & $80.0\%$ / $18.2\,\text{cm}$ & $72.0\% / 79.0\%$ & $\cdot$ \\
    Mean-Trajectory Ens. (violates Law~2) & $5\times$ & $68.0\% / 96.0\%$ & $72.0\%$ & $60.0\%$ / $3.15\,\text{cm}$ & $80.0\%$ / $26.1\,\text{cm}$ & $68.7\% / 77.0\%$ & $\cdot$ \\
    Unweighted Cost Ens. (no reweighting) & $5\times$ & $73.3\% / 97.3\%$ & $70.7\%$ & $64.0\%$ / $3.10\,\text{cm}$ & $74.7\%$ / $28.8\,\text{cm}$ & $69.7\% / 76.7\%$ & $\cdot$ \\
    \orbitsel{} (Ours, $m{=}1$) & $1\times$ & $\mathbf{82.7\%} / 97.3\%$ & $72.0\%$ & $60.0\%$ / $3.09\,\text{cm}$ & $74.7\%$ / $\mathbf{17.2\,\text{cm}}$ & $71.3\% / 76.0\%$ & $\cdot$ \\
    \textbf{\orbitplan{} (Ours, $m{=}5$)} & $\mathbf{5\times}$ & $\mathbf{82.7\% / 100.0\%}$ & $\mathbf{77.3\%}$ & $\mathbf{68.0\%}$ / $\mathbf{2.84\,\text{cm}}$ & $77.3\%$ / $19.2\,\text{cm}$ & $\mathbf{75.0\% / 80.7\%}$ & \textbf{Ref.} \\
    Privileged Physics (\textit{Oracle}) & $1\times$ & $84.0\% / 100.0\%$ & $66.7\%$ & $65.3\%$ / $2.47\,\text{cm}$ & $82.7\%$ / $12.2\,\text{cm}$ & $73.7\% / 78.7\%$ & $0.512$ \\
    \midrule
    \multicolumn{8}{l}{\textit{33\% Wrong-Physics Contamination ($N{=}300$ episodes; pooled $N{=}600$ McNemar $p$-values shown on right)}} \\
    Random Single Clip & $1\times$ & $70.7\% / 92.0\%$ & $66.7\%$ & $41.3\%$ / $5.92\,\text{cm}$ & $72.0\%$ / $26.5\,\text{cm}$ & $60.7\% / 68.0\%$ & $8.3\times 10^{-7}$ \\
    Latent Median (off-manifold) & $1\times$ & $72.0\% / 97.3\%$ & $73.3\%$ & $56.0\%$ / $5.60\,\text{cm}$ & $73.3\%$ / $22.8\,\text{cm}$ & $67.0\% / 75.0\%$ & $4.5\times 10^{-4}$ \\
    Latent Medoid ($1\times$) & $1\times$ & $74.7\% / 94.7\%$ & $69.3\%$ & $65.3\%$ / $2.98\,\text{cm}$ & $64.0\%$ / $31.5\,\text{cm}$ & $68.0\% / 73.3\%$ & $1.1\times 10^{-3}$ \\
    Latent Medoid ($5\times$ matched) & $5\times$ & $70.7\% / 96.0\%$ & $68.0\%$ & $66.7\%$ / $2.88\,\text{cm}$ & $76.0\%$ / $27.9\,\text{cm}$ & $68.7\% / 76.7\%$ & $4.8\times 10^{-3}$ \\
    Behavior Medoid ($1\times$) & $1\times$ & $73.3\% / 93.3\%$ & $64.0\%$ & $61.3\%$ / $4.99\,\text{cm}$ & $76.0\%$ / $16.4\,\text{cm}$ & $68.7\% / 73.7\%$ & $6.4\times 10^{-3}$ \\
    Mean-Trajectory Ens. (violates Law~2) & $5\times$ & $72.0\% / 93.3\%$ & $\mathbf{81.3\%}$ & $57.3\%$ / $4.12\,\text{cm}$ & $74.7\%$ / $23.4\,\text{cm}$ & $68.7\% / 76.7\%$ & $0.011$ \\
    Unweighted Cost Ens. (no reweighting) & $5\times$ & $72.0\% / 97.3\%$ & $74.7\%$ & $57.3\%$ / $3.08\,\text{cm}$ & $77.3\%$ / $23.4\,\text{cm}$ & $68.7\% / 76.7\%$ & $8.4\times 10^{-3}$ \\
    \orbitsel{} (Ours, $m{=}1$) & $1\times$ & $81.3\% / 97.3\%$ & $70.7\%$ & $62.7\%$ / $2.80\,\text{cm}$ & $\mathbf{84.0\%}$ / $\mathbf{14.4\,\text{cm}}$ & $74.0\% / 78.7\%$ & $0.028$ \\
    \textbf{\orbitplan{} (Ours, $m{=}5$)} & $\mathbf{5\times}$ & $\mathbf{84.0\% / 100.0\%}$ & $74.7\%$ & $\mathbf{69.3\%}$ / $\mathbf{2.67\,\text{cm}}$ & $\mathbf{84.0\%}$ / $15.5\,\text{cm}$ & $\mathbf{76.7\% / 82.0\%}$ & \textbf{Ref.} \\
    \bottomrule
  \end{tabular}}
\end{table}

Table~\ref{tab:mpc_main} and Figure~\ref{fig:mpc} report closed-loop CEM planning. On clean pools ($N{=}300$), \textbf{\orbitplan{} ($m{=}5, 5\times$)} reaches \textbf{$80.7\%$} Round-3 success ($75.0\%$ Round-1), proving competitive with the $1\times$ \textbf{Privileged Oracle ($78.7\%$)} without simulator parameters ($+2.0$~pp is not statistically significant, McNemar $p{=}0.512$, and uses $5\times$ budget). Under 33\% contamination ($N{=}300$), \orbitplan{} reaches \textbf{$82.0\%$} ($76.7\%$ Round-1), with no statistically significant degradation detected vs.\ clean pools ($p{=}0.659$). Pooled over $N{=}600$ episodes, \orbitplan{} attains \textbf{$81.3\%$ R3 / $75.8\%$ R1}, beating \textbf{all nine non-oracle baselines after Holm-Bonferroni correction ($p_{\text{HB}} \le 0.028$)}; clustering by $G{=}60$ physics groups (Wilcoxon, Appendix Table~\ref{tab:mpc_stats}) confirms significance against $8/9$ methods ($p \le 0.029$; $7/9$ after Holm-Bonferroni, $p_{\text{HB}} \le 0.045$, \orbitsel{} $p{=}0.058$):
\begin{itemize}[leftmargin=1.35em,itemsep=1pt,topsep=1pt]
  \item \textbf{Compute-Matched $5\times$ Control:} Wins \textbf{8 of 8} domain-regime cells over $5\times$ Latent Medoid ($+5.3$~pp R3, $p_{\text{HB}}{=}0.024$, group $p_{\text{HB}}{=}0.028$; $+7.8$~pp R1, $p{=}2.3\times 10^{-5}$).
  \item \textbf{Empirical Verification of Law~2:} Beats $5\times$ Mean-Trajectory Ensemble ($+4.5$~pp R3, $p_{\text{HB}}{=}0.025$, group $p_{\text{HB}}{=}0.045$; $+7.2$~pp R1, $p{=}6.5\times 10^{-5}$). Tracking elite variance across 30 CEM steps (Figure~\ref{fig:mpc}(b)) confirms Theorem~\ref{thm:law2}: Mean-Trajectory inflates variance to \textbf{$1.40\times$}, while Expected-Cost suppresses it to \textbf{$0.60\times$} (Reacher) and \textbf{$0.56\times$} (Push-T).
  \item \textbf{Reliability Reweighting and Ensemble Diversity:} Beats $5\times$ Unweighted Cost Ensemble ($+4.7$~pp R3, $p_{\text{HB}}{=}0.025$) and $1\times$ \orbitsel{} ($+4.0$~pp, $p_{\text{HB}}{=}0.028$). On 3D tasks ($N{=}300$, Figure~\ref{fig:mpc}(c), Appendix Table~\ref{tab:msize}), giving one clip $5\times$ CEM drops success ($70.3\% \to 69.3\%$, tripling BeerPong off-table throws to $13.3\%$), whereas $m \in \{3, 5, 8\}$ clips reach $74.3\%\text{--}75.3\%$ (peaking at $75.3\%$ for $m{=}3$).
\end{itemize}

\subsection{Out-of-Distribution Extrapolation, Reproducibility, and Efficiency}
\label{sec:ood}

\begin{figure}[t]
  \centering
  \includegraphics[width=0.67\linewidth]{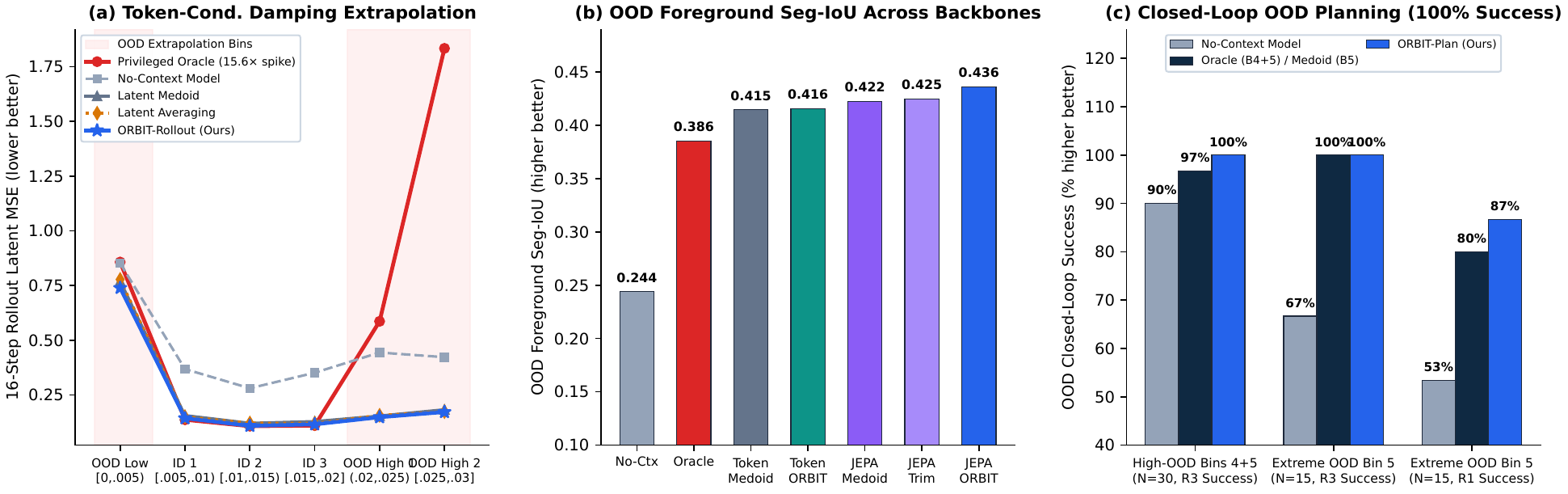}
  \caption{\textbf{Six-bin OOD Reacher extrapolation.} \textbf{(a)}~Oracle spikes $15.6\times$ on Bin~5 ($1.833$), whereas \orbitroll{} stays stable ($0.171$). \textbf{(b)}~Top OOD Seg-IoU ($0.436$ on JEPA-AdaLN, 6/6 bins). \textbf{(c)}~\orbitplan{} hits \textbf{$100\%$} on Bins~4+5 ($N{=}30$) and Bin~5 ($N{=}15$, $-53\%$ joint error).}
  \label{fig:ood}
\end{figure}

\paragraph{True OOD Physics Extrapolation.}
Figure~\ref{fig:ood} evaluates continuous six-bin Reacher damping extrapolation. Passing OOD scalars to the Privileged Oracle triggers a $15.6\times$ error spike on High OOD Bin~5 ($1.833$, $>4\times$ worse than No-Context at $0.422$). Staying on valid clips cuts Bin-5 error $>10\times$ vs.\ Oracle ($0.171$), wins 6/6 JEPA-AdaLN bins ($0.361$ vs.\ $0.374$), and achieves top OOD Seg-IoU ($0.436$). In OOD MPC, \orbitplan{} hits \textbf{$100.0\%$} on Bins~4+5 and \textbf{$100.0\%$ R3 / $86.7\%$ R1} on Extreme Bin~5 (vs.\ $66.7\% / 53.3\%$ No-Context), cutting joint error $53\%$ ($0.081$ vs.\ $0.173$).

\paragraph{Reproducibility, Tuned TTO, and End-to-End A100 Efficiency.}
Across five seeds ($300$ trials/split, Appendix Figure~\ref{fig:repro}, Table~\ref{tab:tto_per_env}), \orbitroll{} wins 40/40 pairs ($+16.3\%$ Clean, $p \le 1.0\times 10^{-11}$; $+18.8\%$ Contam, $p \le 2.5\times 10^{-10}$, $+2.9$~pp over raw LOOCV), peaking at $\beta{=}1.0$. On our 16-config TTO grid (Appendix~\ref{app:tto_grid}), \orbitroll{} beats all 16/16 settings on the 4-domain aggregate ($+16.7\%$ vs.\ $+15.7\%$ Clean; $+19.1\%$ vs.\ $+10.8\%$ Contam) and $7/8$ cells (TTO edges Clean FetchSlide, $0.0244$ vs.\ $0.0281$; $L_2$-regularized TTO stays $<1\times$ drift on Push-T, $0.91\text{--}0.94\times$, and BeerPong Contam, $0.43\times$). On A100 (Appendix Table~\ref{tab:e2e_latency}), \orbit{} calibration ($2.07\text{--}2.96\,\text{s}$) saves $7.70\text{--}8.70\,\text{s}$ over 20-step TTO ($9.77\text{--}11.66\,\text{s}$): $1\times$ \orbitsel{} stays faster for all $K \ge 1$ queries and 30-step CEM ($0.74\text{--}0.84\,\text{s}$/step), $m{=}5$ \orbitroll{} ($112\text{--}200\,\text{ms}$) up to $K{=}53\text{--}106$ rollouts/calibration, and $5\times$ \orbitplan{} matches $5\times$ Medoid ($3.66\text{--}4.18\,\text{s}$/step). Even at $M{=}3$, \orbitroll{} gains $+11.8\%$ over Medoid and $+31.8\%$ over Latent Avg.\ at 40\% corruption (Appendix~\ref{app:efficiency}).

\section{Limitations, Future Directions, and Conclusion}
\label{sec:conclusion}

\paragraph{Limitations and Future Work.}
Four boundaries define \orbit{}'s scope: (1)~$\mathcal{O}(M^2)$ LOOCV ($<3\,\text{s}$ for $M \le 20$) needs subsampled anchors for $M \gg 100$; (2)~unsupervised consistency relies on an empirical majority-consistency operating assumption (practical breakdown depends on cluster size and relative internal consistency, Appendix~\ref{app:rebuttal_diag}), and contrast weakens on tiny-object globally pooled encoders (JEPA-AdaLN FetchSlide, $\mathrm{PR}{=}1.14$), where \orbittrim{} is a fallback; (3)~trajectory averaging in \orbitroll{} slightly widens decoded area/ghosting vs.\ \orbitsel{}, so future imagined RL/self-play should sample individual rollouts $c_i \sim w$ or score per-hypothesis returns (as in \orbitplan{}); and (4)~evaluation uses PhysiCalWorld with continuous OOD focused on Reacher damping, leaving real-world robotics and broader video models to future work.

\paragraph{Conclusion.}
Mechanistic diagnostics and projection tests clarified two calibration principles: combining valid on-manifold conditioning with behavior-space variance reduction (\textbf{Law~1}), and scoring quadratic planning costs per hypothesis before aggregation (\textbf{Law~2}). Synthesizing both yields \textbf{\orbit{}}, a training-free, zero-backprop framework across token-, prefix-, and JEPA-conditioned models that beats representation averaging, aggregate tuned TTO, and all non-oracle baselines while achieving competitive control with a privileged oracle without simulator parameters.

\newpage
\bibliographystyle{plainnat}
\bibliography{references}

@article{luo2026physicalworld,
  title={{PhysiCalWorld}: In-Context Physics Calibration for World Models},
  author={Luo, Yunhao and He, Wentao and Dai, Yinpei and Nam, Hyelin and Fu, Hongze and Chai, Joyce and Fazeli, Nima and Park, Jeong Joon},
  journal={arXiv preprint arXiv:2610.30125},
  year={2026},
  url={https://arxiv.org/abs/2610.30125}
}

@article{zhou2024dinowm,
  title={{DINO-WM}: World Models on Pre-trained Visual Features Enable Zero-shot Planning},
  author={Zhou, Gaoyue and Pan, Hengkai and LeCun, Yann and Pinto, Lerrel},
  journal={arXiv preprint arXiv:2411.04983},
  year={2024},
  url={https://arxiv.org/abs/2411.04983}
}

@article{maes2026leworldmodel,
  title={{LeWorldModel}: Stable End-to-End Joint-Embedding Predictive Architecture from Pixels},
  author={Maes, Lucas and Le Lidec, Quentin and Scieur, Damien and LeCun, Yann and Balestriero, Randall},
  journal={arXiv preprint arXiv:2603.19312},
  year={2026},
  url={https://arxiv.org/abs/2603.19312}
}

@article{wang2026temporalstraightening,
  title={Temporal Straightening for Latent Planning},
  author={Wang, Ying and Bounou, Oumayma and Zhou, Gaoyue and Balestriero, Randall and Rudner, Tim G. J. and LeCun, Yann and Ren, Mengye},
  journal={arXiv preprint arXiv:2603.12231},
  year={2026},
  url={https://arxiv.org/abs/2603.12231}
}

@article{hafner2025dreamerv3,
  title={Mastering Diverse Control Tasks Through World Models},
  author={Hafner, Danijar and Pasukonis, Jurgis and Ba, Jimmy and Lillicrap, Timothy},
  journal={Nature},
  volume={640},
  pages={647--653},
  year={2025},
  note={arXiv:2301.04104},
  url={https://arxiv.org/abs/2301.04104}
}

@inproceedings{hansen2024tdmpc2,
  title={{TD-MPC2}: Scalable, Robust World Models for Continuous Control},
  author={Hansen, Nicklas and Su, Hao and Wang, Xiaolong},
  booktitle={International Conference on Learning Representations (ICLR)},
  year={2024},
  url={https://arxiv.org/abs/2310.16828}
}

@inproceedings{ha2018worldmodels,
  title={Recurrent World Models Facilitate Policy Evolution},
  author={Ha, David and Schmidhuber, J{\"u}rgen},
  booktitle={Advances in Neural Information Processing Systems (NeurIPS)},
  year={2018},
  url={https://arxiv.org/abs/1809.01999}
}

@inproceedings{bruce2024genie,
  title={Genie: Generative Interactive Environments},
  author={Bruce, Jake and Dennis, Michael D. and Edwards, Ashley and Parker-Holder, Jack and Shi, Yuge and Hughes, Edward and Lai, Matthew and Mavalankar, Aditi and Steigerwald, Richie and Apps, Chris and Aytar, Yusuf and Bechtle, Sarah and Behbahani, Feryal and Chan, Stephanie and Heess, Nicolas and Gonzalez, Lucy and Osindero, Simon and Ozair, Sherjil and Reed, Scott and Zhang, Jingwei and Zolna, Konrad and Clune, Jeff and de Freitas, Nando and Singh, Satinder and Rockt{\"a}schel, Tim},
  booktitle={International Conference on Machine Learning (ICML)},
  year={2024},
  url={https://arxiv.org/abs/2402.15391}
}

@inproceedings{yang2024unisim,
  title={Learning Interactive Real-World Simulators},
  author={Yang, Sherry and Du, Yilun and Ghasemipour, Seyed Kamyar Seyed and Tompson, Jonathan and Kaelbling, Leslie Pack and Schuurmans, Dale and Abbeel, Pieter},
  booktitle={International Conference on Learning Representations (ICLR)},
  year={2024},
  url={https://arxiv.org/abs/2310.06114}
}

@inproceedings{assran2023ijepa,
  title={Self-Supervised Learning from Images with a Joint-Embedding Predictive Architecture},
  author={Assran, Mahmoud and Duval, Quentin and Misra, Ishan and Bojanowski, Piotr and Vincent, Pascal and Rabbat, Michael and LeCun, Yann and Ballas, Nicolas},
  booktitle={IEEE/CVF Conference on Computer Vision and Pattern Recognition (CVPR)},
  year={2023},
  url={https://arxiv.org/abs/2301.08243}
}

@article{bardes2024vjepa,
  title={Revisiting Feature Prediction for Learning Visual Representations from Video},
  author={Bardes, Adrien and Garrido, Quentin and Ponce, Jean and Chen, Xinlei and Rabbat, Michael and LeCun, Yann and Assran, Mahmoud and Ballas, Nicolas},
  journal={arXiv preprint arXiv:2404.08471},
  year={2024},
  url={https://arxiv.org/abs/2404.08471}
}

@article{oquab2024dinov2,
  title={{DINOv2}: Learning Robust Visual Features without Supervision},
  author={Oquab, Maxime and Darcet, Timoth{\'e}e and Moutakanni, Th{\'e}o and Vo, Huy and Szafraniec, Marc and Khalidov, Vasil and Fernandez, Pierre and Haziza, Daniel and Massa, Francisco and El-Nouby, Alaaeldin and Assran, Mahmoud and Ballas, Nicolas and Galuba, Wojciech and Howes, Russell and Huang, Po-Yao and Li, Shang-Wen and Misra, Ishan and Rabbat, Michael and Sharma, Vasu and Synnaeve, Gabriel and Xu, Hu and Jegou, Herv{\'e} and Mairal, Julien and Labatut, Patrick and Joulin, Armand and Bojanowski, Piotr},
  journal={Transactions on Machine Learning Research (TMLR)},
  year={2024},
  url={https://arxiv.org/abs/2304.07193}
}

@inproceedings{chua2018pets,
  title={Deep Reinforcement Learning in a Handful of Trials using Probabilistic Dynamics Models},
  author={Chua, Kurtland and Calandra, Roberto and McAllister, Rowan and Levine, Sergey},
  booktitle={Advances in Neural Information Processing Systems (NeurIPS)},
  year={2018},
  url={https://arxiv.org/abs/1805.12114}
}

@inproceedings{janner2019mbpo,
  title={When to Trust Your Model: Model-Based Policy Optimization},
  author={Janner, Michael and Fu, Justin and Zhang, Marvin and Levine, Sergey},
  booktitle={Advances in Neural Information Processing Systems (NeurIPS)},
  year={2019},
  url={https://arxiv.org/abs/1906.08253}
}

@inproceedings{yu2020mopo,
  title={{MOPO}: Model-Based Offline Policy Optimization},
  author={Yu, Tianhe and Thomas, Garrett and Yu, Lantao and Ermon, Stefano and Zou, James and Levine, Sergey and Finn, Chelsea and Ma, Tengyu},
  booktitle={Advances in Neural Information Processing Systems (NeurIPS)},
  year={2020},
  url={https://arxiv.org/abs/2005.13239}
}

@inproceedings{kidambi2020morel,
  title={{MOReL}: Model-Based Offline Reinforcement Learning},
  author={Kidambi, Rahul and Rajeswaran, Aravind and Netrapalli, Praneeth and Joachims, Thorsten},
  booktitle={Advances in Neural Information Processing Systems (NeurIPS)},
  year={2020},
  url={https://arxiv.org/abs/2005.05951}
}

@article{deboer2005cem,
  title={A Tutorial on the Cross-Entropy Method},
  author={De Boer, Pieter-Tjerk and Kroese, Dirk P. and Mannor, Shie and Rubinstein, Reuven Y.},
  journal={Annals of Operations Research},
  volume={134},
  number={1},
  pages={19--67},
  year={2005},
  url={https://link.springer.com/article/10.1007/s10479-005-5724-z}
}

@inproceedings{yu2017uposi,
  title={Preparing for the Unknown: Learning a Universal Policy with Online System Identification},
  author={Yu, Wenhao and Tan, Jie and Liu, C. Karen and Turk, Greg},
  booktitle={Robotics: Science and Systems (RSS)},
  year={2017},
  url={https://arxiv.org/abs/1702.02453}
}

@inproceedings{kumar2021rma,
  title={{RMA}: Rapid Motor Adaptation for Legged Robots},
  author={Kumar, Ashish and Fu, Zipeng and Pathak, Deepak and Malik, Jitendra},
  booktitle={Robotics: Science and Systems (RSS)},
  year={2021},
  url={https://www.roboticsproceedings.org/rss17/p011.pdf}
}

@inproceedings{nagabandi2019learning,
  title={Learning to Adapt in Dynamic, Real-World Environments Through Meta-Reinforcement Learning},
  author={Nagabandi, Anusha and Clavera, Ignasi and Liu, Simin and Fearing, Ronald S. and Abbeel, Pieter and Levine, Sergey and Finn, Chelsea},
  booktitle={International Conference on Learning Representations (ICLR)},
  year={2019},
  url={https://arxiv.org/abs/1803.11347}
}

@inproceedings{rakelly2019pearl,
  title={Efficient Off-Policy Meta-Reinforcement Learning via Probabilistic Context Variables},
  author={Rakelly, Kate and Zhou, Aurick and Quillen, Deirdre and Finn, Chelsea and Levine, Sergey},
  booktitle={International Conference on Machine Learning (ICML)},
  year={2019},
  url={https://arxiv.org/abs/1903.08254}
}

@inproceedings{sun2020ttt,
  title={Test-Time Training with Self-Supervision for Generalization under Distribution Shifts},
  author={Sun, Yu and Wang, Xiaolong and Liu, Zhuang and Miller, John and Efros, Alexei A. and Hardt, Moritz},
  booktitle={International Conference on Machine Learning (ICML)},
  year={2020},
  url={https://arxiv.org/abs/1909.13231}
}

@inproceedings{wang2021tent,
  title={Tent: Fully Test-Time Adaptation by Entropy Minimization},
  author={Wang, Dequan and Shelhamer, Evan and Liu, Shaoteng and Olshausen, Bruno and Darrell, Trevor},
  booktitle={International Conference on Learning Representations (ICLR)},
  year={2021},
  url={https://arxiv.org/abs/2006.10726}
}

@inproceedings{hansen2021pad,
  title={Self-Supervised Policy Adaptation during Deployment},
  author={Hansen, Nicklas and Jangir, Rishabh and Sun, Yu and Aleny{\`a}, Guillem and Abbeel, Pieter and Efros, Alexei A. and Pinto, Lerrel and Wang, Xiaolong},
  booktitle={International Conference on Learning Representations (ICLR)},
  year={2021},
  url={https://arxiv.org/abs/2007.04309}
}

@inproceedings{arvanitidis2018latent,
  title={Latent Space Oddity: on the Curvature of Deep Generative Models},
  author={Arvanitidis, Georgios and Hansen, Lars Kai and Hauberg, S{\o}ren},
  booktitle={International Conference on Learning Representations (ICLR)},
  year={2018},
  url={https://arxiv.org/abs/1710.11379}
}

@inproceedings{darcet2024registers,
  title={Vision Transformers Need Registers},
  author={Darcet, Timoth{\'e}e and Oquab, Maxime and Mairal, Julien and Bojanowski, Piotr},
  booktitle={International Conference on Learning Representations (ICLR)},
  year={2024},
  url={https://arxiv.org/abs/2309.16588}
}

@inproceedings{li2023othellogpt,
  title={Emergent World Representations: Exploring a Sequence Model Trained on a Synthetic Task},
  author={Li, Kenneth and Hopkins, Aspen K. and Bau, David and Vi{\'e}gas, Fernanda and Pfister, Hanspeter and Wattenberg, Martin},
  booktitle={International Conference on Learning Representations (ICLR)},
  year={2023},
  url={https://arxiv.org/abs/2210.13382}
}

@article{liu2026physicallygrounded,
  title={Toward Physically Grounded {JEPA} World Models for Goal-Conditioned Robotic Planning},
  author={Liu, Muyuan and Huang, Yue and Liang, Zheng and Gao, Xiang},
  journal={arXiv preprint arXiv:2609.03565},
  year={2026},
  url={https://arxiv.org/abs/2609.03565}
}

@inproceedings{liao2026supermimic,
  title={{SuperMimic}: Scaling Humanoid Whole-Body Control with One Differentiable World Model},
  author={Liao, Qiayuan and Shao, Yiyang and Long, Junfeng and Zakka, Kevin and Horowitz, Roberto and Abbeel, Pieter and Sreenath, Koushil},
  booktitle={Conference on Robot Learning (CoRL)},
  year={2026},
  url={https://arxiv.org/abs/2610.28480}
}

@inproceedings{hafner2020dreamer,
  title={Dream to Control: Learning Behaviors by Latent Imagination},
  author={Hafner, Danijar and Lillicrap, Timothy and Ba, Jimmy and Norouzi, Mohammad},
  booktitle={International Conference on Learning Representations (ICLR)},
  year={2020},
  url={https://arxiv.org/abs/1912.01603}
}

@inproceedings{caron2021dino,
  title={Emerging Properties in Self-Supervised Vision Transformers},
  author={Caron, Mathilde and Touvron, Hugo and Misra, Ishan and J{\'e}gou, Herv{\'e} and Mairal, Julien and Bojanowski, Piotr and Joulin, Armand},
  booktitle={IEEE/CVF International Conference on Computer Vision (ICCV)},
  year={2021},
  url={https://arxiv.org/abs/2104.14294}
}

@article{assran2025vjepa2,
  title={{V-JEPA 2}: Self-Supervised Video Models Enable Understanding, Prediction and Planning},
  author={Assran, Mahmoud and Bardes, Adrien and Fan, David and Garrido, Quentin and Howes, Russell and Muckley, Matthew and Rizvi, Ammar and Roberts, Claire and Sinha, Koustuv and Zholus, Artem and Arnaud, Sergio and Gejji, Abha and Martin, Ada and Hogan, Francois Robert and Dugas, Daniel and Bojanowski, Piotr and Khalidov, Vasil and Labatut, Patrick and Massa, Francisco and Szafraniec, Marc and Krishnakumar, Kapil and Li, Yong and Ma, Xiaodong and Chandar, Sarath and Meier, Franziska and LeCun, Yann and Rabbat, Michael and Ballas, Nicolas},
  journal={arXiv preprint arXiv:2506.09985},
  year={2025},
  url={https://arxiv.org/abs/2506.09985}
}

@article{bissiri2016general,
  title={A General Framework for Updating Belief Distributions},
  author={Bissiri, Pier Giovanni and Holmes, Chris C. and Walker, Stephen G.},
  journal={Journal of the Royal Statistical Society Series B: Statistical Methodology},
  volume={78},
  number={5},
  pages={1103--1130},
  year={2016},
  url={https://arxiv.org/abs/1306.6430}
}

\newpage
\appendix
\section{Derivations of Structural Principles and Algorithm Pseudocode}
\label{app:proofs}

\begin{algorithm}[h]
\caption{\orbit{}: Unified On-Manifold Rollout Inference and Planning}
\label{alg:orbit}
\small
\begin{algorithmic}[1]
\REQUIRE Frozen world model $f_\theta$, unlabeled clips $\mathcal{C}=\{c_1,\dots,c_M\}$, defaults $T{=}2$, $\beta{=}1$, $m{=}5$.
\STATE \textbf{Phase 1 (Forward-only, once per scene):} Compute $L_{ij}$ via Eq.~\eqref{eq:loocv_mat} in parallel, normalize to $\tilde{L}_{ij}$ via Eq.~\eqref{eq:cauchy_floor}, and run $T{=}2$ generalized Gibbs reliability-reweighting updates via Eq.~\eqref{eq:gibbs_em} to obtain weights $w$.
\STATE \textbf{Phase 2 (On-manifold execution):}
\STATE \quad \textbf{\orbitroll{} (Law~1):} Output $\hat{s}_{t+1:H} = \sum_{i=1}^M w_i\,f_\theta(s_t, a_{t:H}; c_i)$ (or \orbitsel{} top-1 clip for crisp single-trajectory kinematics).
\STATE \quad \textbf{\orbitplan{} (Law~2):} Select top-$m$ clips $\mathcal{S}_m$ with renormalized $\tilde{w}_i$ and run CEM minimizing $\sum_{i \in \mathcal{S}_m} \tilde{w}_i \|f_\theta(a; c_i) - g\|_2^2$ ($m{=}1$ gives $1\times$ \orbitsel{}).
\end{algorithmic}
\end{algorithm}

\paragraph{Derivation of Proposition~\ref{prop:law1} (Law 1: Behavior-Space Variance Reduction vs.\ Latent Distortion).}
Let $X_i = f_\theta(s_t, a; c_i) \in \R^D$ denote the on-manifold rollout conditioned on clip $c_i$, and define the behavior-space average $\hat{s}_{\mathrm{beh}} = \sum_{i=1}^M w_i X_i$ with $w \in \Delta^{M-1}$. Applying the standard Hilbert-space bias-variance decomposition to the expected single-clip squared error relative to the true future latent trajectory $s^\star \in \R^D$ yields
\begin{align}
  \sum_{i=1}^M w_i \|X_i - s^\star\|_2^2
  &= \sum_{i=1}^M w_i \|(X_i - \hat{s}_{\mathrm{beh}}) + (\hat{s}_{\mathrm{beh}} - s^\star)\|_2^2 \nonumber\\
  &= \sum_{i=1}^M w_i \|X_i - \hat{s}_{\mathrm{beh}}\|_2^2 + \|\hat{s}_{\mathrm{beh}} - s^\star\|_2^2
     + 2\Big\langle \underbrace{\sum_{i=1}^M w_i (X_i - \hat{s}_{\mathrm{beh}})}_{=\,0},\; \hat{s}_{\mathrm{beh}} - s^\star \Big\rangle.
\end{align}
Rearranging terms gives $\|\hat{s}_{\mathrm{beh}} - s^\star\|_2^2 = \sum_{i=1}^M w_i \|X_i - s^\star\|_2^2 - \Var_w(X_i)$, establishing strict MSE reduction below expected single-clip error whenever $\Var_w(X_i) > 0$. For latent averaging $\hat{s}_{\mathrm{rep}} = f_\theta(s_t, a; \bar{z}_w)$, let $\delta = \hat{s}_{\mathrm{rep}} - \hat{s}_{\mathrm{beh}}$ so that $\|\delta\|_2^2 = \Delta_{\mathrm{J}}(w)$. Expanding $\|\hat{s}_{\mathrm{rep}} - s^\star\|_2^2 = \|\delta + (\hat{s}_{\mathrm{beh}} - s^\star)\|_2^2$ gives
\[
  \|\hat{s}_{\mathrm{rep}} - s^\star\|_2^2 - \|\hat{s}_{\mathrm{beh}} - s^\star\|_2^2 = \Delta_{\mathrm{J}}(w) + 2\langle \delta,\, \hat{s}_{\mathrm{beh}} - s^\star \rangle.
\]
Note that while $\Delta_{\mathrm{J}}(w) \ge 0$, the inner product $2\langle \delta, \hat{s}_{\mathrm{beh}} - s^\star \rangle$ can theoretically be negative if nonlinear distortion accidentally cancels residual prediction bias; consequently, universal dominance is not guaranteed purely algebraically, and Section~\ref{sec:experiments} tests this empirical tradeoff directly across four domains and three architectures. $\square$

\paragraph{Derivation of Theorem~\ref{thm:law2} (Law 2: Variance Penalty of Expected-Cost Planning).}
Setting $X_i = f_\theta(a; c_i)$ and substituting the goal latent $g \in \R^D$ for $s^\star$ in the same Hilbert-space bias-variance identity gives
\begin{align}
  J_{\mathrm{cost}}(a) &= \E_{i \sim w}\!\big[\|X_i - g\|_2^2\big] \nonumber\\
  &= \big\|\E_{i \sim w}[X_i] - g\big\|_2^2 + \E_{i \sim w}\!\big[\|X_i - \E_w[X_i]\|_2^2\big]
   = J_{\mathrm{traj}}(a) + \Var_{i \sim w}(X_i).
\end{align}
Because $\Var_{i \sim w}(X_i) \ge 0$, minimizing expected cost $J_{\mathrm{cost}}(a)$ automatically penalizes disagreement across hypotheses, whereas minimizing mean-trajectory cost $J_{\mathrm{traj}}(a)$ drops the variance penalty identically. Because mutually agreeing hypotheses can still share systematic physical bias, accurate reliability weights $w$ remain essential alongside Law~2. $\square$

\section{Full 9-Checkpoint Comparison, Cross-Architecture Breakdown, and Qualitative Rollouts}
\label{app:lit}

\begin{figure}[h]
  \centering
  \includegraphics[width=\linewidth]{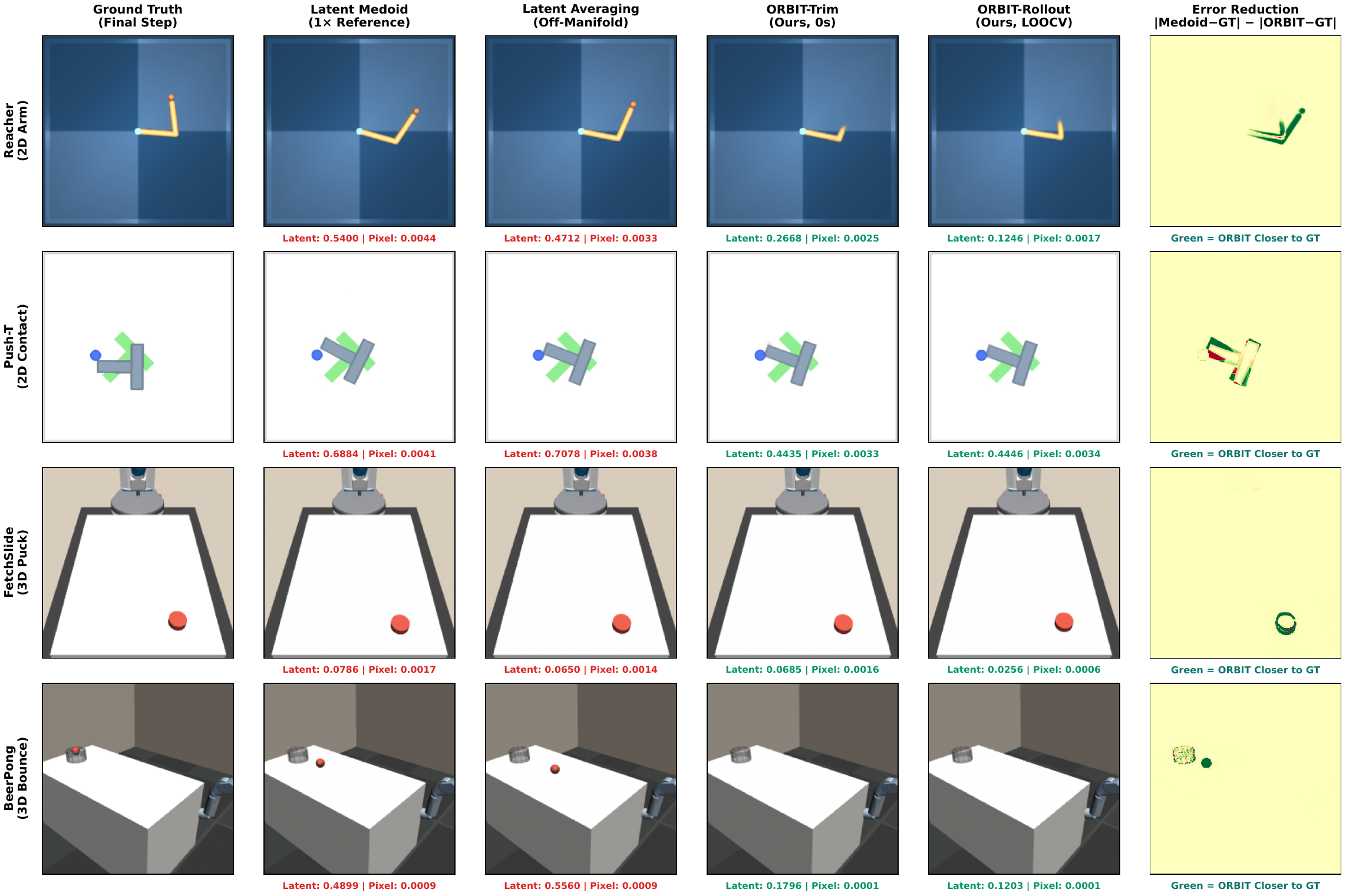}
  \caption{\textbf{Qualitative decoded RGB final-step rollouts across all four physical domains (unseen physics groups).} Comparing Ground Truth against Latent Medoid, off-manifold Latent Averaging, \orbittrim{}, and \orbitroll{} (green pixels highlight regions where \orbitroll{} lies closer to ground truth than Latent Medoid, concentrated directly on moving objects).}
  \label{fig:qual_app}
\end{figure}

Tables~\ref{tab:lit_full} and~\ref{tab:cross_arch_app} report the complete 9-checkpoint literature comparison (Latent MSE, decoded Pixel MSE, and U-Net Foreground Seg-IoU) alongside the per-backbone cross-architecture breakdown for Token-Conditioned, Prefix-Conditioned, and JEPA-AdaLN models under our unified \orbitroll{} weighting. Figure~\ref{fig:qual_app} visualizes decoded RGB final-step rollouts across all four physical domains.

\begin{table}[h]
  \caption{\textbf{Full 9-checkpoint baseline comparison and decoder-level metrics across all four benchmarks ($G{=}15$ unseen physics groups per domain, $10$ held-out queries per group).} Each cell reports Rollout Latent MSE ($\downarrow$) / Pixel MSE ($\downarrow$) / U-Net Foreground Seg-IoU ($\uparrow$).}
  \label{tab:lit_full}
  \centering
  \resizebox{\linewidth}{!}{%
  \begin{tabular}{lcccc}
    \toprule
    \textbf{Model / Method} & \textbf{Reacher (2D)} & \textbf{Push-T (2D)} & \textbf{FetchSlide (3D)} & \textbf{BeerPong (3D)} \\
    \midrule
    No-Context World Model (DINO-WM) & $0.3314$ / $0.0115$ / $0.369$ & $0.3090$ / $0.0099$ / $0.570$ & $0.0519$ / $0.0035$ / $0.694$ & $0.1566$ / $0.0027$ / $0.311$ \\
    Long-History World Model & $0.2810$ / $0.0105$ / $0.417$ & $0.2980$ / $0.0097$ / $0.579$ & $0.0766$ / $0.0050$ / $0.585$ & $0.1721$ / $0.0028$ / $0.266$ \\
    Trajectory-Straightened WM (TS-WM) & $0.0649^\dagger$ / $0.0113$ / $0.341$ & $0.1098^\dagger$ / $0.0097$ / $0.571$ & $0.0106^\dagger$ / $0.0053$ / $0.559$ & $0.1224^\dagger$ / $0.0029$ / $0.265$ \\
    Estimated Physics (Random Clip) & $0.2009$ / $0.0077$ / $0.527$ & $0.2606$ / $0.0084$ / $0.629$ & $0.0382$ / $0.0028$ / $0.739$ & $0.0960$ / $0.0020$ / $0.466$ \\
    Estimated Physics (Median) & $0.1810$ / $0.0071$ / $0.551$ & $0.2272$ / $0.0075$ / $0.660$ & $0.0341$ / $0.0025$ / $0.764$ & $0.0817$ / $0.0019$ / $0.500$ \\
    Privileged Physics (\textit{Oracle}) & $0.1333$ / $0.0058$ / $0.608$ & $0.2218$ / $0.0073$ / $0.669$ & $0.0302$ / $0.0021$ / $0.792$ & $0.0795$ / $0.0018$ / $0.518$ \\
    \midrule
    Token-Cond.: Random Single Clip & $0.1817$ / $0.0071$ / $0.544$ & $0.2281$ / $0.0075$ / $0.662$ & $0.0350$ / $0.0025$ / $0.775$ & $0.0957$ / $0.0020$ / $0.479$ \\
    Token-Cond.: Latent Medoid & $0.1709$ / $0.0069$ / $0.558$ & $0.2030$ / $0.0068$ / $0.687$ & $0.0317$ / $0.0022$ / $0.800$ & $0.0899$ / $0.0019$ / $0.492$ \\
    Token-Cond.: Latent Averaging & $0.1567$ / $0.0064$ / $0.580$ & $0.2072$ / $0.0070$ / $0.680$ & $0.0301$ / $0.0021$ / $0.810$ & $0.0906$ / $0.0019$ / $0.489$ \\
    Token-Cond.: Behavior Medoid ($1\times$) & $0.1669$ / $0.0067$ / $0.565$ & $0.1949$ / $0.0067$ / $0.693$ & $0.0315$ / $0.0022$ / $0.801$ & $0.0888$ / $0.0019$ / $0.496$ \\
    Token-Cond.: \orbittrim{} (Ours, $0\,\text{s}$) & $0.1458$ / $0.0064$ / $0.574$ & $0.1761$ / $0.0064$ / $0.700$ & $0.0299$ / $0.0021$ / $0.806$ & $0.0817$ / $0.0018$ / $0.500$ \\
    \textbf{Token-Cond.: \orbitroll{} (Clean)} & $\mathbf{0.1256}$ / $\mathbf{0.0060}$ / $\mathbf{0.596}$ & $\mathbf{0.1725}$ / $\mathbf{0.0062}$ / $\mathbf{0.705}$ & $\mathbf{0.0269}$ / $\mathbf{0.0019}$ / $\mathbf{0.822}$ & $\mathbf{0.0778}$ / $\mathbf{0.0018}$ / $\mathbf{0.504}$ \\
    \textbf{Token-Cond.: \orbitroll{} (Contam-33)} & $0.1324$ / $0.0061$ / $0.587$ & $0.1705$ / $0.0062$ / $0.704$ & $0.0271$ / $0.0019$ / $0.819$ & $0.0779$ / $0.0017$ / $0.501$ \\
    \bottomrule
    \multicolumn{5}{l}{\footnotesize $^\dagger$TS-WM uses its own non-DINOv2 latent space (latent MSE scales are non-comparable; Pixel MSE and Seg-IoU are directly comparable).}
  \end{tabular}}
\end{table}

\begin{table}[h]
  \caption{\textbf{Cross-architecture generality of unified \orbitroll{} ($T{=}2, \beta{=}1$) across Token-Conditioned, Prefix-Conditioned (no explicit $z_{\text{phy}}$), and JEPA-AdaLN backbones.} Latent MSE ($\downarrow$) on Clean / 33\%-Contaminated pools ($G{=}15$ groups per domain, $12$ held-out queries per group).}
  \label{tab:cross_arch_app}
  \centering
  \resizebox{\linewidth}{!}{%
  \begin{tabular}{llccccr}
    \toprule
    \textbf{Backbone} & \textbf{Environment} & \textbf{Ref.\ (Clean / Cont.)} & \textbf{Latent Avg.} & \textbf{\orbitroll{} (Ours)} & \textbf{Wins (Clean / Cont.)} & \textbf{Gain (Clean / Cont.)} \\
    \midrule
    \multirow{4}{*}{\shortstack[l]{Token-Cond.\\(DINO-WM)}}
      & Reacher (2D)    & $0.1696$ / $0.1730$ & $0.1565$ / $0.2011$ & $\mathbf{0.1270}$ / $\mathbf{0.1290}$ & 15/15 \,/\, 15/15 & $+25.1\%$ / $+25.5\%$ \\
      & Push-T (2D)     & $0.1921$ / $0.2053$ & $0.2024$ / $0.2455$ & $\mathbf{0.1688}$ / $\mathbf{0.1721}$ & 15/15 \,/\, 15/15 & $+12.1\%$ / $+16.2\%$ \\
      & FetchSlide (3D) & $0.0333$ / $0.0330$ & $0.0300$ / $0.0335$ & $\mathbf{0.0275}$ / $\mathbf{0.0273}$ & 13/15 \,/\, 13/15 & $+17.3\%$ / $+17.3\%$ \\
      & BeerPong (3D)   & $0.0906$ / $0.0949$ & $0.0914$ / $0.1160$ & $\mathbf{0.0793}$ / $\mathbf{0.0781}$ & 13/15 \,/\, 15/15 & $+12.5\%$ / $+17.7\%$ \\
    \midrule
    \multirow{4}{*}{\shortstack[l]{Prefix-Cond.\\(no $z_{\text{phy}}$)}}
      & Reacher (2D)    & $0.2425$ / $0.2942$ & N/A & $\mathbf{0.1757}$ / $\mathbf{0.1745}$ & 15/15 \,/\, 15/15 & $+27.5\%$ / $+40.7\%$ \\
      & Push-T (2D)     & $0.2738$ / $0.2939$ & N/A & $\mathbf{0.2141}$ / $\mathbf{0.2134}$ & 15/15 \,/\, 15/15 & $+21.8\%$ / $+27.4\%$ \\
      & FetchSlide (3D) & $0.0343$ / $0.0432$ & N/A & $\mathbf{0.0291}$ / $\mathbf{0.0292}$ & 15/15 \,/\, 15/15 & $+15.0\%$ / $+32.3\%$ \\
      & BeerPong (3D)   & $0.1065$ / $0.1305$ & N/A & $\mathbf{0.0830}$ / $\mathbf{0.0828}$ & 15/15 \,/\, 15/15 & $+22.0\%$ / $+36.5\%$ \\
    \midrule
    \multirow{4}{*}{\shortstack[l]{JEPA-AdaLN\\(LeWM-PW)}}
      & Reacher (2D)    & $0.0852$ / $0.0773$ & $0.0653$ / $0.1000$ & $\mathbf{0.0471}$ / $\mathbf{0.0534}$ & 13/15 \,/\, 11/15 & $+44.6\%$ / $+30.9\%$ \\
      & Push-T (2D)     & $0.0882$ / $0.0899$ & $0.0846$ / $0.1661$ & $\mathbf{0.0777}$ / $\mathbf{0.0792}$ & 9/15 \,/\, 10/15  & $+11.9\%$ / $+11.9\%$ \\
      & FetchSlide (3D) & $0.0360$ / $0.0366$ & $0.0369$ / $0.0392$ & $\mathbf{0.0352}$ / $0.0366$ & 12/15 \,/\, 8/15  & $+2.1\%$ / $-0.2\%$ \\
      & BeerPong (3D)   & $0.9952$ / $1.0055$ & $1.0633$ / $1.3687$ & $\mathbf{0.8747}$ / $\mathbf{0.8227}$ & 13/15 \,/\, 14/15 & $+12.1\%$ / $+18.2\%$ \\
    \bottomrule
  \end{tabular}}
\end{table}

\section{Extended Ablations: Component Breakdown, 5-Seed Reproducibility, and 16-Configuration TTO Grid}
\label{app:tto_grid}

\begin{figure}[h]
  \centering
  \includegraphics[width=0.96\linewidth]{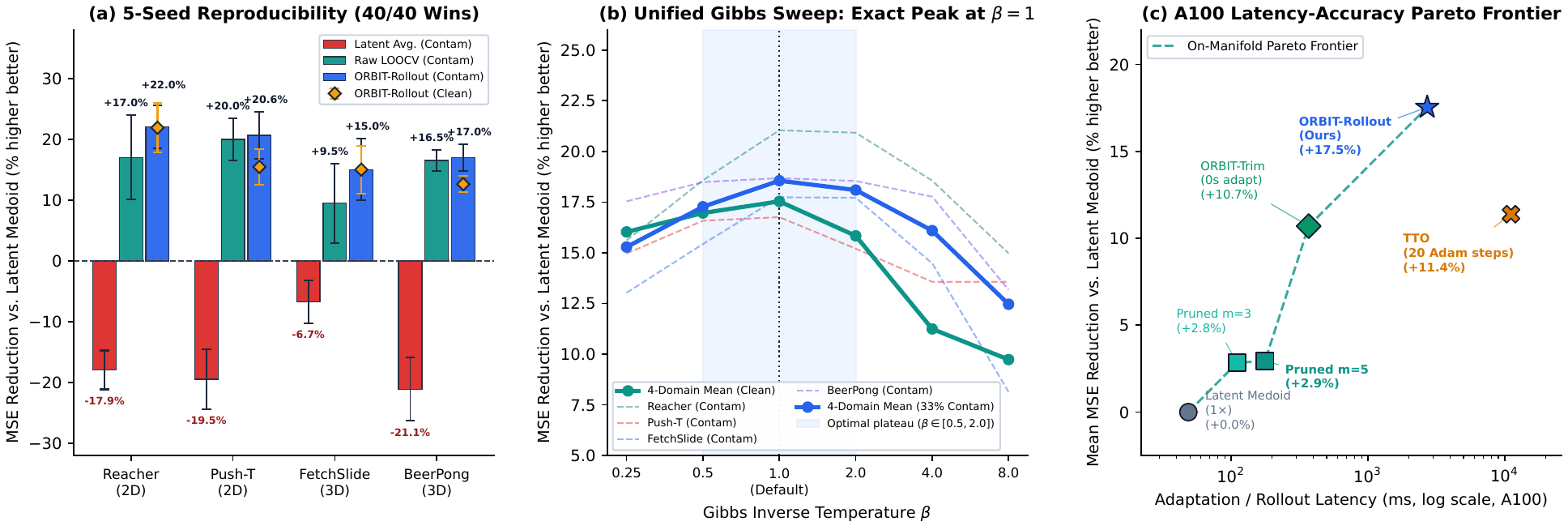}
  \caption{\textbf{5-seed reproducibility, Gibbs temperature sensitivity, and A100 Pareto frontier.} \textbf{(a)}~Across five seeds, \orbitroll{} wins \textbf{40/40} trials (Clean $+16.3\%$, Contam $+18.8\%$, $p \le 2.5\times 10^{-10}$). \textbf{(b)}~Unified \orbit{} peaks cleanly at default $\beta{=}1.0$ on both regimes. \textbf{(c)}~\orbit{} dominates the A100 latency-accuracy frontier over zero-LOOCV pruned ensembles ($m \in \{3,5\}$), \orbittrim{}, and 20-step gradient TTO ($4\times$ faster than TTO with higher accuracy).}
  \label{fig:repro}
\end{figure}

\begin{figure}[h]
  \centering
  \includegraphics[width=0.92\linewidth]{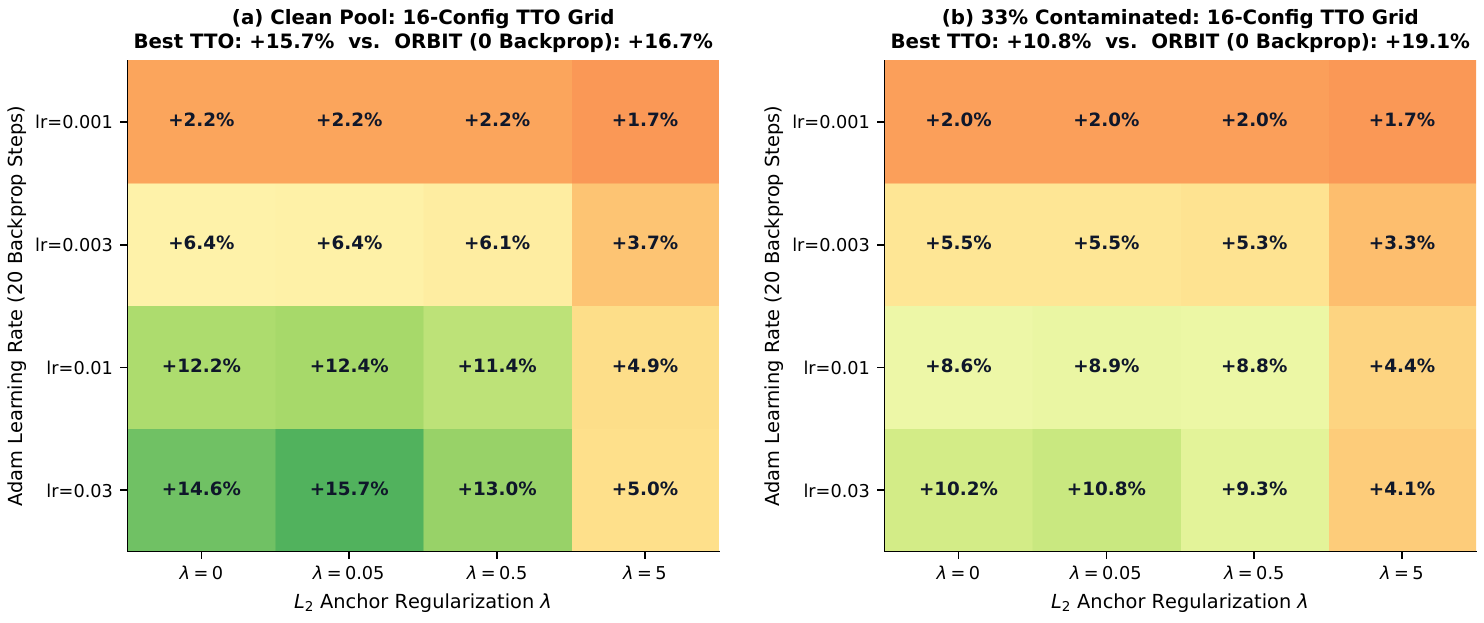}
  \caption{\textbf{Full 16-configuration gradient TTO grid ($\mathrm{lr} \times \lambda$, 20 backpropagation steps, 4-domain mean MSE reduction vs.\ Latent Medoid).} Zero-backpropagation \orbitroll{} outperforms all 16 of 16 tuned TTO configurations on both Clean pools ($+16.7\%$ vs.\ $+15.7\%$) and 33\%-Contaminated pools ($+19.1\%$ vs.\ $+10.8\%$).}
  \label{fig:tto_grid_app}
\end{figure}

Table~\ref{tab:component_ablation} dissects every component of Eqs.~\eqref{eq:cauchy_floor}--\eqref{eq:gibbs_em} under 33\% contamination. Figure~\ref{fig:repro} reports 5-seed reproducibility ($40/40$ wins), the unified Gibbs $\beta$-sweep peaking cleanly at default $\beta{=}1.0$, and the synchronized NVIDIA A100 latency-accuracy Pareto frontier. Figure~\ref{fig:tto_grid_app} and Table~\ref{tab:tto_per_env} detail our fair 16-configuration gradient TTO grid ($\mathrm{lr} \in \{10^{-3}, 3\times 10^{-3}, 10^{-2}, 3\times 10^{-2}\}$, $\lambda \in \{0, 0.05, 0.5, 5.0\}$, 20 backpropagation steps), where zero-backpropagation \orbitroll{} outperforms all 16 of 16 tuned TTO configurations on both Clean ($+16.7\%$ vs.\ $+15.7\%$) and 33\%-Contaminated pools ($+19.1\%$ vs.\ $+10.8\%$).

\begin{table}[h]
  \caption{\textbf{Component and iteration ablation of \orbit{} under 33\% contamination (4-domain mean across $G{=}15$ groups per domain).} Each component of Eqs.~\eqref{eq:cauchy_floor}--\eqref{eq:gibbs_em} contributes monotonically, cutting top-1 outlier misselection in half relative to raw LOOCV while avoiding over-sharpening at $T{=}5$.}
  \label{tab:component_ablation}
  \centering
  \resizebox{0.94\linewidth}{!}{%
  \begin{tabular}{lccc}
    \toprule
    \textbf{Ablation Variant} & \textbf{Normalization / Target Weighting} & \textbf{4-Domain Mean Gain ($\uparrow$)} & \textbf{Top-1 Outlier Rate ($\downarrow$)} \\
    \midrule
    Uniform Behavior Mean ($\beta{=}0$) & None (equal $1/M$ clip weights) & $+11.3\%$ & $33.3\%$ (mass) \\
    Raw LOOCV ($T{=}1$) & Raw $L_{ij}$, uniform targets $r^{(0)}$ & $+16.0\%$ & $16.7\%$ \\
    Raw LOOCV ($T{=}2$) & Raw $L_{ij}$, 2-step reweighting $r^{(1)}{=}w^{(1)}$ & $+16.3\%$ & $11.7\%$ \\
    Column-Median LOOCV ($T{=}2$) & $L_{ij}/m_j$ (unbounded, no floor), $T{=}2$ & $+17.3\%$ & $10.0\%$ \\
    Scale-Bounded Cauchy-Floored ($T{=}1$) & Eq.~\eqref{eq:cauchy_floor} with $0.5\bar{m}$ floor, 1 step & $+17.5\%$ & $11.7\%$ \\
    \textbf{Full \orbit{} ($T{=}2, \beta{=}1$, Default)} & \textbf{Eq.~\eqref{eq:cauchy_floor} + 2-step reweighting Eq.~\eqref{eq:gibbs_em}} & $\mathbf{+18.6\%}$ & $\mathbf{8.3\%}$ \\
    Over-Iterated \orbit{} ($T{=}5$) & Eq.~\eqref{eq:cauchy_floor} + 5-step reweighting (over-sharp) & $+17.8\%$ & $13.3\%$ \\
    \bottomrule
  \end{tabular}}
\end{table}

\begin{table}[h]
  \caption{\textbf{5-seed open-loop reproducibility ($\mu \pm \sigma$, $75$ group-seed trials per domain, $12$ held-out queries per group) and best-of-16 tuned TTO comparison.}}
  \label{tab:tto_per_env}
  \centering
  \resizebox{\linewidth}{!}{%
  \begin{tabular}{llcccc}
    \toprule
    \textbf{Environment} & \textbf{Split} & \textbf{Latent Medoid} & \textbf{Latent Avg.} & \textbf{\orbitroll{} (5-seed, wins, $p$)} & \textbf{Best-of-16 Tuned TTO (drift, $p$)} \\
    \midrule
    Reacher (2D)    & Clean  & $0.1671 \pm 0.0036$ & $0.1575 \pm 0.0040$ & $\mathbf{0.1304 \pm 0.0042}$ (72/75, $1.1\times 10^{-13}$) & $0.1337$ ($2.64\times$, $p{=}0.0004$) \\
    Reacher (2D)    & Contam & $0.1691 \pm 0.0050$ & $0.1994 \pm 0.0058$ & $\mathbf{0.1318 \pm 0.0041}$ (75/75, $5.3\times 10^{-14}$) & $0.1374$ ($3.10\times$, $p{=}0.0026$) \\
    Push-T (2D)     & Clean  & $0.1962 \pm 0.0078$ & $0.2010 \pm 0.0081$ & $\mathbf{0.1658 \pm 0.0059}$ (71/75, $1.8\times 10^{-13}$) & $0.1752$ ($0.91\times$, $p{=}0.0054$) \\
    Push-T (2D)     & Contam & $0.2097 \pm 0.0056$ & $0.2508 \pm 0.0152$ & $\mathbf{0.1663 \pm 0.0056}$ (71/75, $1.4\times 10^{-13}$) & $0.2113$ ($0.94\times$, $p{=}0.0479$) \\
    FetchSlide (3D) & Clean  & $0.0330 \pm 0.0009$ & $0.0307 \pm 0.0011$ & $0.0281 \pm 0.0012$ (67/75, $1.0\times 10^{-11}$) & $\mathbf{0.0244}$ ($1.50\times$, $p{=}6.1\times 10^{-5}$) \\
    FetchSlide (3D) & Contam & $0.0333 \pm 0.0021$ & $0.0356 \pm 0.0020$ & $\mathbf{0.0283 \pm 0.0014}$ (64/75, $2.5\times 10^{-10}$) & $0.0294$ ($1.73\times$, $p{=}0.0256$) \\
    BeerPong (3D)   & Clean  & $0.0947 \pm 0.0045$ & $0.0964 \pm 0.0045$ & $\mathbf{0.0827 \pm 0.0031}$ (70/75, $3.7\times 10^{-13}$) & $0.0930$ ($1.03\times$, $p{=}0.6788$, NS) \\
    BeerPong (3D)   & Contam & $0.0996 \pm 0.0058$ & $0.1204 \pm 0.0030$ & $\mathbf{0.0826 \pm 0.0040}$ (72/75, $1.1\times 10^{-13}$) & $0.0961$ ($0.43\times$, $p{=}0.4212$, NS) \\
    \bottomrule
  \end{tabular}}
\end{table}

\section{Context Pool Efficiency, Severe Contamination, and Ensemble-Size Details}
\label{app:efficiency}

\begin{table}[h]
  \caption{\textbf{Context pool scaling ($M \in \{3, 6, 10\}$) and severe corruption sweeps ($c \in \{2, 4\}$ mismatched clips out of $10$) for unified \orbitroll{}.} Reported as 4-domain mean latent MSE reduction versus Latent Medoid (or Latent Averaging in parentheses).}
  \label{tab:efficiency}
  \centering
  \resizebox{\linewidth}{!}{%
  \begin{tabular}{lccccc}
    \toprule
    \textbf{Regime} & \textbf{Reacher} & \textbf{Push-T} & \textbf{FetchSlide} & \textbf{BeerPong} & \textbf{4-Domain Mean Gain} \\
    \midrule
    Small Pool ($M{=}3$ clips)   & $0.1482$ & $0.1833$ & $0.0321$ & $0.0813$ & $+11.8\%$ vs.\ Medoid \\
    Medium Pool ($M{=}6$ clips)  & $0.1331$ & $0.1799$ & $0.0276$ & $0.0801$ & $+11.9\%$ vs.\ Medoid \\
    Full Pool ($M{=}10$ clips)   & $0.1256$ & $0.1742$ & $0.0268$ & $0.0791$ & $+16.0\%$ vs.\ Medoid \\
    \midrule
    $20\%$ Corrupt ($c{=}2/10$)  & $0.1329$ & $0.1739$ & $0.0270$ & $0.0792$ & $+16.0\%$ ($+24.4\%$ vs.\ Lat.\ Avg.) \\
    $40\%$ Corrupt ($c{=}4/10$)  & $0.1330$ & $0.1713$ & $0.0279$ & $0.0779$ & $+21.2\%$ ($+31.8\%$ vs.\ Lat.\ Avg.) \\
    \bottomrule
  \end{tabular}}
\end{table}

Table~\ref{tab:efficiency} confirms that \orbitroll{} delivers $+11.8\%$ error reduction with as few as $M{=}3$ unlabeled clips and maintains $+21.2\%$ gain over Latent Medoid ($+31.8\%$ over Latent Averaging) even when $40\%$ of the context pool comes from mismatched physics. For closed-loop planning on 3D FetchSlide and BeerPong ($N{=}75$ per cell), Table~\ref{tab:msize} details the complete ensemble-size and single-donor $5\times$ compute ablation plotted in Figure~\ref{fig:mpc}(c).

\begin{table}[h]
  \caption{\textbf{Closed-loop ensemble size ($m \in \{1, 3, 5, 8\}$) and compute-matched single-donor ($m{=}1, 5\times$ CEM) ablation on 3D FetchSlide and BeerPong ($N{=}75$ per cell; $N{=}300$ total).} Reported as success rate / physical endpoint error.}
  \label{tab:msize}
  \centering
  \resizebox{\linewidth}{!}{%
  \begin{tabular}{lccccc}
    \toprule
    \textbf{Condition} & \textbf{$m{=}1$ ($1\times$)} & \textbf{$m{=}1$ ($5\times$ CEM)} & \textbf{$m{=}3$ ($3\times$)} & \textbf{$m{=}5$ ($5\times$, Def.)} & \textbf{$m{=}8$ ($8\times$)} \\
    \midrule
    FetchSlide Clean     & $60.0\%$ / $3.09\,\text{cm}$ & $64.0\%$ / $2.82\,\text{cm}$ & $68.0\%$ / $3.01\,\text{cm}$ & $\mathbf{68.0\%}$ / $\mathbf{2.84\,\text{cm}}$ & $64.0\%$ / $2.97\,\text{cm}$ \\
    FetchSlide Contam-33 & $62.7\%$ / $2.80\,\text{cm}$ & $66.7\%$ / $2.65\,\text{cm}$ & $69.3\%$ / $2.72\,\text{cm}$ & $69.3\%$ / $2.67\,\text{cm}$ & $\mathbf{70.7\%}$ / $\mathbf{2.53\,\text{cm}}$ \\
    BeerPong Clean       & $74.7\%$ / $17.2\,\text{cm}$ & $68.0\%$ / $33.2\,\text{cm}$ & $76.0\%$ / $22.5\,\text{cm}$ & $77.3\%$ / $19.2\,\text{cm}$ & $\mathbf{78.7\%}$ / $\mathbf{18.8\,\text{cm}}$ \\
    BeerPong Contam-33   & $84.0\%$ / $14.4\,\text{cm}$ & $78.7\%$ / $19.3\,\text{cm}$ & $\mathbf{88.0\%}$ / $\mathbf{7.9\,\text{cm}}$ & $84.0\%$ / $15.5\,\text{cm}$ & $84.0\%$ / $14.5\,\text{cm}$ \\
    \midrule
    \textbf{4-Cell Mean ($N{=}300$)} & $70.3\%$ & $69.3\%$ & $\mathbf{75.3\%}$ & $74.7\%$ & $74.3\%$ \\
    \bottomrule
  \end{tabular}}
\end{table}

\begin{table}[h]
  \caption{\textbf{End-to-end NVIDIA A100-SXM4-40GB wall-clock latency breakdown and TTO break-even analysis.} Calibration is paid once per physics regime ($M{=}12$ clips); inference/CEM costs recur per query or control step. $K_{\text{break}}$ is the number of consecutive open-loop rollouts per calibration up to which \orbit{} remains strictly faster end-to-end than 20-step Gradient TTO ($9.77\text{--}11.66\,\text{s}$ calibration $+ 1\times$ rollout).}
  \label{tab:e2e_latency}
  \centering
  \resizebox{\linewidth}{!}{%
  \begin{tabular}{lcccccc}
    \toprule
    \textbf{Method} & \textbf{One-Time Calib.} & \textbf{Per-Query Open-Loop} & \textbf{Break-Even $K_{\text{break}}$ vs.\ TTO} & \textbf{CEM Step ($300$ / $1500$)} & \textbf{Full 30-Step CEM + Calib.} \\
    \midrule
    Latent Medoid ($1\times$)         & $0.00\,\text{s}$ & $31.0\text{--}55.3\,\text{ms}$  & Always faster       & $0.74\text{--}0.84\,\text{s}$ & $22.1\text{--}25.2\,\text{s}$ \\
    \orbittrim{} ($0\,\text{s}$ adapt, $M{=}12$) & $0.00\,\text{s}$ & $245\text{--}438\,\text{ms}$ & $30\text{--}54$ queries & N/A (open-loop) & N/A \\
    Gradient TTO (20 Adam steps, $1\times$) & $9.77\text{--}11.66\,\text{s}$ & $31.0\text{--}55.3\,\text{ms}$ & Ref. & $0.74\text{--}0.84\,\text{s}$ & $34.9\text{--}36.8\,\text{s}$ \\
    \textbf{\orbitsel{} ($m{=}1, 1\times$)} & $2.07\text{--}2.96\,\text{s}$ & $31.0\text{--}55.3\,\text{ms}$ & \textbf{All $K \ge 1$ ($7.7\text{--}8.7\,\text{s}$ faster)} & $0.74\text{--}0.84\,\text{s}$ & $\mathbf{24.9\text{--}28.1\,\text{s}}$ \\
    \textbf{\orbitroll{} ($m{=}5$)}   & $2.07\text{--}2.96\,\text{s}$ & $112\text{--}200\,\text{ms}$  & \textbf{$53\text{--}106$ queries} & N/A & N/A \\
    \textbf{\orbitroll{} (full $M{=}12$)} & $2.07\text{--}2.96\,\text{s}$ & $245\text{--}438\,\text{ms}$ & $23\text{--}40$ queries & N/A & N/A \\
    \textbf{\orbitplan{} ($m{=}5, 5\times$)} & $2.07\text{--}2.96\,\text{s}$ & N/A & N/A & $3.66\text{--}4.18\,\text{s}$ & $112.7\text{--}128.4\,\text{s}$ \\
    \bottomrule
  \end{tabular}}
\end{table}

\begin{table}[h]
  \caption{\textbf{Multiplicity-adjusted and group-clustered statistical tests for closed-loop MPC (Table~\ref{tab:mpc_main}, \orbitplan{} vs.\ each method).} Reports pooled $N{=}600$ ($N{=}300$ Clean for context-free baselines) exact paired McNemar $p$, Holm-Bonferroni adjusted McNemar $p_{\text{HB}}$ across all 9 non-oracle baselines, and two-sided Wilcoxon signed-rank tests clustered over $G{=}60$ domain-physics groups ($15$ groups $\times$ $4$ domains) to account for repeated physics instances.}
  \label{tab:mpc_stats}
  \centering
  \resizebox{\linewidth}{!}{%
  \begin{tabular}{lcccccc}
    \toprule
    \textbf{Baseline Compared Against \orbitplan{}} & \textbf{ORBIT / Base R3} & \textbf{Wins / Losses} & \textbf{McNemar $p$} & \textbf{Holm-Bonf.\ $p_{\text{HB}}$} & \textbf{60-Group Wilcoxon $p$} & \textbf{Group $p_{\text{HB}}$} \\
    \midrule
    No-Context World Model (Clean, $N{=}300$) & $80.7\%$ / $60.0\%$ & $77 / 15$ & $3.3\times 10^{-11}$ & $2.9\times 10^{-10}$ & $1.2\times 10^{-6}$ & $1.1\times 10^{-5}$ \\
    Random Single Clip ($N{=}600$)            & $81.3\%$ / $71.8\%$ & $95 / 38$ & $8.3\times 10^{-7}$  & $6.6\times 10^{-6}$  & $1.5\times 10^{-5}$ & $1.2\times 10^{-4}$ \\
    Latent Median ($N{=}600$)                 & $81.3\%$ / $74.8\%$ & $79 / 40$ & $4.5\times 10^{-4}$  & $3.1\times 10^{-3}$  & $1.4\times 10^{-3}$ & $9.5\times 10^{-3}$ \\
    Latent Medoid $1\times$ ($N{=}600$)       & $81.3\%$ / $75.3\%$ & $76 / 40$ & $1.1\times 10^{-3}$  & $6.4\times 10^{-3}$  & $4.6\times 10^{-3}$ & $0.028$ \\
    Latent Medoid $5\times$ matched ($N{=}600$) & $81.3\%$ / $76.0\%$ & $77 / 45$ & $4.8\times 10^{-3}$ & $0.024$              & $5.8\times 10^{-3}$ & $0.028$ \\
    Behavior Medoid ($N{=}600$)               & $81.3\%$ / $76.3\%$ & $72 / 42$ & $6.4\times 10^{-3}$  & $0.025$              & $5.5\times 10^{-3}$ & $0.028$ \\
    Unweighted Cost Ens.\ ($N{=}600$)         & $81.3\%$ / $76.7\%$ & $67 / 39$ & $8.4\times 10^{-3}$  & $0.025$              & $0.029$             & $0.058$ \\
    Mean-Trajectory Ens.\ (violates Law~2)    & $81.3\%$ / $76.8\%$ & $66 / 39$ & $0.011$              & $0.025$              & $0.015$             & $0.045$ \\
    \orbitsel{} $1\times$ ($N{=}600$)         & $81.3\%$ / $77.3\%$ & $67 / 43$ & $0.028$              & $0.028$              & $0.058$             & $0.058$ \\
    \midrule
    Privileged Physics Oracle (Clean, $1\times$) & $80.7\%$ / $78.7\%$ & $32 / 26$ & $0.512$ (NS)     & N/A                  & $0.221$ (NS)        & N/A \\
    \orbitplan{} Contam vs.\ Clean ($N{=}300$)   & $82.0\%$ / $80.7\%$ & $25 / 21$ & $0.659$ (NS)     & N/A                  & N/A                 & N/A \\
    \bottomrule
  \end{tabular}}
\end{table}

\clearpage
\section{Targeted Scientific Audits: Manifold Projection, Coherent Contamination, Uncertainty Proxy, Kinematics, and Ensemble Baselines}
\label{app:rebuttal_diag}

\begin{figure}[h]
  \centering
  \includegraphics[width=0.96\linewidth]{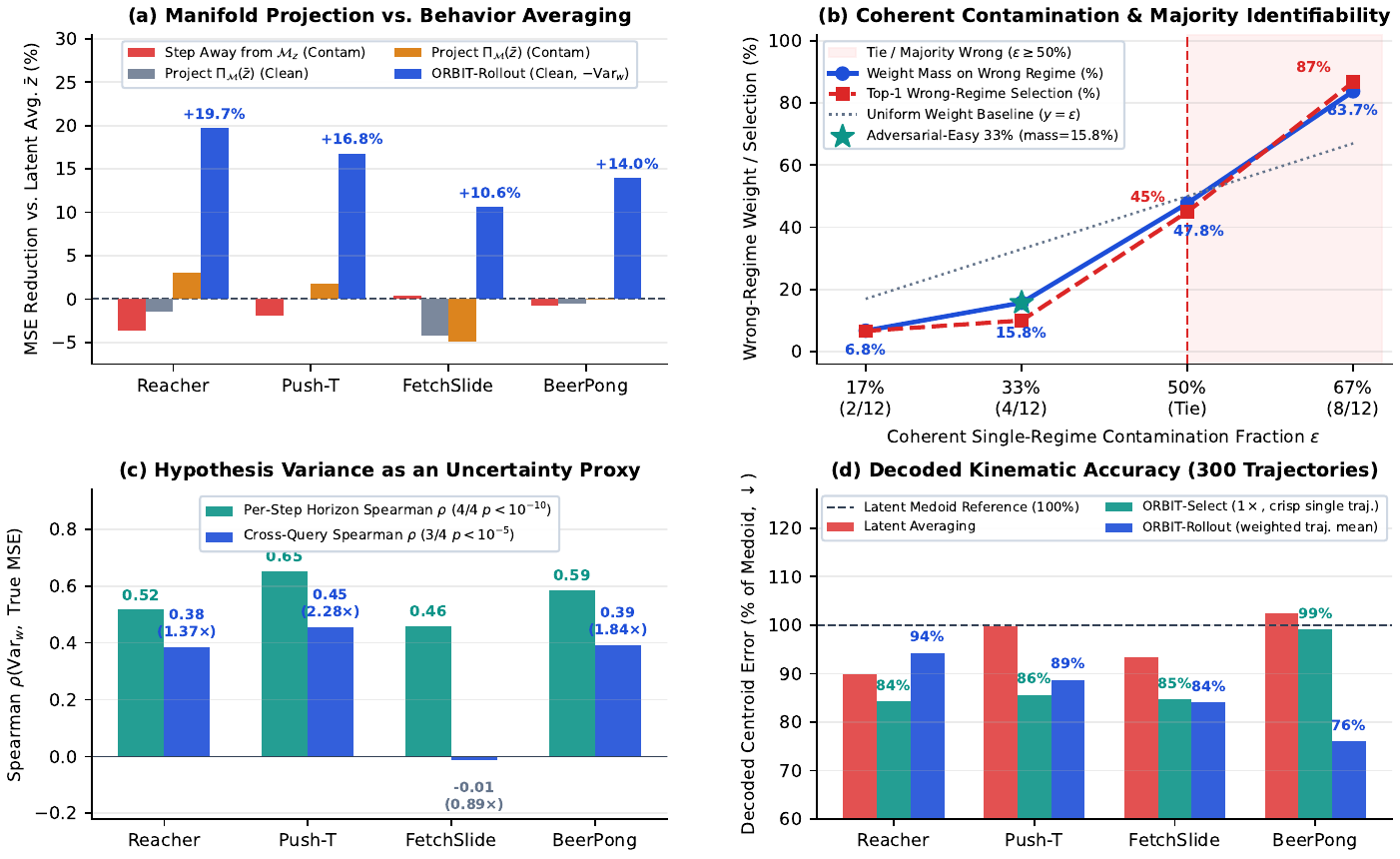}
  \caption{\textbf{Four targeted scientific audits across all four physical domains.} \textbf{(a)}~Manifold projection $\Pi_{\M}(\bar{z})$ onto a disjoint 300-clip training library vs.\ stepping away from $\M$ and behavior-space \orbitroll{}. \textbf{(b)}~Coherent single-regime and adversarial-easy contamination breakdown curve across $\epsilon \in \{17\%, 33\%, 50\%, 67\%\}$, illustrating observed breakdown near the $\epsilon{=}50\%$ tie boundary. \textbf{(c)}~Spearman rank correlation between \orbit{} hypothesis variance $\Var_w$ and true squared error across steps (partially horizon-confounded, 4/4 positive) and across queries (cleaner uncertainty proxy, 3/4 positive). \textbf{(d)}~Decoded U-Net centroid error across 300 trajectories comparing single-clip \orbitsel{} and weighted-average \orbitroll{}.}
  \label{fig:rebuttal_app}
\end{figure}

To directly evaluate manifold projection, conventional ensemble alternatives, coherent contamination boundaries, uncertainty error-association, and decoded physical consistency, we conducted five targeted diagnostic suites across all four domains ($G{=}15$ unseen validation physics groups per domain, summarized visually in Figure~\ref{fig:rebuttal_app} and quantitatively in Tables~\ref{tab:expA}--\ref{tab:w3_ensembles}).

\begin{table}[h]
  \caption{\textbf{Manifold-projection intervention (Exp~A, latent MSE $\downarrow$, relative change vs.\ $\bar{z}$ in parentheses).} $\Pi_{\M}(\bar{z})$ projects $\bar{z}$ to its nearest valid embedding in a strictly disjoint 300-clip training-split reference library $\mathcal{Z}_{\text{ref}}$; Away and Orth apply equal-norm perturbations moving directly away from or orthogonal to $\Pi_{\M}(\bar{z})$. Finite-library projection alters manifold proximity, regime alignment, and context informativeness simultaneously; gains remain modest compared to behavior-space \orbitroll{}.}
  \label{tab:expA}
  \centering
  \resizebox{\linewidth}{!}{%
  \begin{tabular}{llccccc}
    \toprule
    \textbf{Domain} & \textbf{Split} & \textbf{Latent Avg.\ $\bar{z}$} & \textbf{Project $\Pi_{\M}(\bar{z})$} & \textbf{Same-Norm Away} & \textbf{Same-Norm Orth.} & \textbf{\orbitroll{} (Ours)} \\
    \midrule
    Reacher    & Clean  & $0.1567$ & $0.1590$ ($-1.4\%$) & $0.1585$ ($-1.1\%$) & $0.1573$ ($-0.4\%$) & $\mathbf{0.1258}$ ($\mathbf{+19.7\%}$) \\
    Reacher    & Contam & $0.2032$ & $0.1971$ ($+3.0\%$) & $0.2105$ ($-3.6\%$) & N/A                 & $\mathbf{0.1324}$ ($\mathbf{+34.8\%}$) \\
    Push-T     & Clean  & $0.2072$ & $0.2071$ ($+0.0\%$) & $0.2106$ ($-1.7\%$) & $0.2067$ ($+0.2\%$) & $\mathbf{0.1724}$ ($\mathbf{+16.8\%}$) \\
    Push-T     & Contam & $0.2507$ & $0.2461$ ($+1.8\%$) & $0.2554$ ($-1.9\%$) & N/A                 & $\mathbf{0.1705}$ ($\mathbf{+32.0\%}$) \\
    FetchSlide & Clean  & $0.0301$ & $0.0314$ ($-4.2\%$) & $0.0296$ ($+1.7\%$) & $0.0303$ ($-0.4\%$) & $\mathbf{0.0269}$ ($\mathbf{+10.6\%}$) \\
    FetchSlide & Contam & $0.0289$ & $0.0303$ ($-4.9\%$) & $0.0288$ ($+0.4\%$) & N/A                 & $\mathbf{0.0271}$ ($\mathbf{+6.2\%}$) \\
    BeerPong   & Clean  & $0.0906$ & $0.0911$ ($-0.5\%$) & $0.0901$ ($+0.5\%$) & $0.0913$ ($-0.8\%$) & $\mathbf{0.0779}$ ($\mathbf{+14.0\%}$) \\
    BeerPong   & Contam & $0.1089$ & $0.1088$ ($+0.1\%$) & $0.1096$ ($-0.7\%$) & N/A                 & $\mathbf{0.0779}$ ($\mathbf{+28.5\%}$) \\
    \bottomrule
  \end{tabular}}
\end{table}

\begin{table}[h]
  \caption{\textbf{Coherent single-regime \& adversarial-easy contamination breakdown (Exp~B, 4-domain mean across $G{=}15$ groups/domain).} All mismatched clips originate from \emph{one} coherent wrong physics regime; Adv.-Easy 33\% draws all 4 mismatched clips from the single most predictable (lowest median self-error) wrong regime in each domain.}
  \label{tab:expB}
  \centering
  \resizebox{\linewidth}{!}{%
  \begin{tabular}{lcccccc}
    \toprule
    \textbf{Contamination Protocol} & \textbf{Lat.\ Avg.\ Gain} & \textbf{Raw LOOCV Gain} & \textbf{\orbitroll{} Gain} & \textbf{Wrong-Regime Mass} & \textbf{Top-1 Wrong Rate} & \textbf{Regime Status} \\
    \midrule
    Coherent $17\%$ ($2/12$ same wrong)     & $-6.4\%$  & $+15.8\%$ & $\mathbf{+16.8\%}$ & $6.8\%$  & $6.7\%$  & Clean majority ($\epsilon < 0.5$) \\
    Coherent $33\%$ ($4/12$ same wrong)     & $-20.6\%$ & $+13.8\%$ & $\mathbf{+17.0\%}$ & $15.8\%$ & $10.0\%$ & Clean majority ($\epsilon < 0.5$) \\
    Adv.-Easy $33\%$ ($4/12$ easiest wrong) & $-21.6\%$ & $+13.4\%$ & $\mathbf{+17.5\%}$ & $15.8\%$ & $10.0\%$ & Clean majority ($\epsilon < 0.5$) \\
    \midrule
    Coherent $50\%$ ($6/12$ exact tie)      & $+0.6\%$  & $+24.3\%$ & $+20.9\%$          & $47.8\%$ & $45.0\%$ & Identifiability boundary ($\epsilon{=}0.5$) \\
    Coherent $67\%$ ($8/12$ wrong majority) & $+10.8\%$ & $+18.6\%$ & $+8.9\%$           & $83.7\%$ & $86.7\%$ & Wrong majority ($\epsilon > 0.5$) \\
    \bottomrule
  \end{tabular}}
\end{table}

\begin{table}[h]
  \caption{\textbf{Uncertainty proxy association (Exp~C) and decoded physical/kinematic consistency (Exp~D, 300 decoded trajectories = 75/domain).} Exp~C measures Spearman rank association between \orbit{} hypothesis variance $\Var_w$ and ground-truth squared error (per-step correlation partially reflects shared horizon growth; cross-query correlation provides a cleaner uncertainty proxy); Exp~D measures U-Net foreground Seg-IoU ($\uparrow$), relative object area error ($\downarrow$), centroid position/velocity error in pixels ($\downarrow$), and multi-blob ghosting frame rate ($\downarrow$).}
  \label{tab:expD}
  \centering
  \resizebox{\linewidth}{!}{%
  \begin{tabular}{lccc|cccc}
    \toprule
    \multirow{2}{*}{\textbf{Domain}} & \multicolumn{3}{c|}{\textbf{Exp~C: $\Var_w$ Error Association}} & \multicolumn{4}{c}{\textbf{Exp~D: Decoded Kinematics (Medoid / \orbitsel{} / \orbitroll{})}} \\
    & \textbf{Step $\rho$} & \textbf{Query $\rho$ ($p$)} & \textbf{Q4/Q1} & \textbf{Seg-IoU ($\uparrow$)} & \textbf{Area Err.\ ($\downarrow$)} & \textbf{Pos.\ / Vel.\ Err.\ px ($\downarrow$)} & \textbf{Ghost Rate ($\downarrow$)} \\
    \midrule
    Reacher    & $+0.517$ & $+0.384$ ($1.2\times 10^{-6}$) & $1.37\times$ & $.559$ / $.599$ / $\mathbf{.607}$ & $1.2\%$ / $\mathbf{1.1\%}$ / $2.8\%$  & $2.98,1.04$ / $\mathbf{2.51,0.88}$ / $2.81,1.07$ & $\mathbf{0.9\%}$ / $1.2\%$ / $1.8\%$ \\
    Push-T     & $+0.653$ & $+0.454$ ($5.3\times 10^{-9}$) & $2.28\times$ & $.697$ / $\mathbf{.713}$ / $.712$ & $0.8\%$ / $\mathbf{0.8\%}$ / $2.2\%$  & $5.49,2.70$ / $\mathbf{4.70,2.39}$ / $4.87,2.64$ & $9.9\%$ / $\mathbf{8.4\%}$ / $10.8\%$ \\
    FetchSlide & $+0.458$ & $-0.013$ ($0.873$, NS)         & $0.89\times$ & $.803$ / $.828$ / $\mathbf{.829}$ & $2.0\%$ / $\mathbf{1.7\%}$ / $1.8\%$  & $1.64,0.45$ / $1.39,\mathbf{0.39}$ / $\mathbf{1.38,0.39}$ & $\mathbf{0.0\%}$ / $\mathbf{0.0\%}$ / $\mathbf{0.0\%}$ \\
    BeerPong   & $+0.586$ & $+0.390$ ($8.4\times 10^{-7}$) & $1.84\times$ & $.505$ / $.513$ / $\mathbf{.516}$ & $\mathbf{10.1\%}$ / $10.2\%$ / $14.3\%$ & $5.90,2.72$ / $5.85,2.73$ / $\mathbf{4.49,2.43}$ & $\mathbf{0.0\%}$ / $0.1\%$ / $0.7\%$ \\
    \bottomrule
  \end{tabular}}
\end{table}

\begin{table}[h]
  \caption{\textbf{Head-to-head comparison against established robust trajectory aggregators and loss-weighted ensembles across four contamination regimes (4-domain mean latent MSE reduction vs.\ Latent Medoid, $\uparrow$, $G{=}60$ domain-physics groups).} All methods operate strictly on the same $M{=}12$ valid on-manifold rollouts with zero backpropagation. The right column reports the paired 4-regime advantage of \orbitroll{} over each baseline in percentage points with stratified 95\% bootstrap CIs ($10{,}000$ resamples across $G{=}60$ groups) and two-sided paired Wilcoxon $p$-values. Per-protocol CIs vs.\ Raw Hedge confirm parity on Clean ($+0.1$~pp $[-0.6, +0.9]$) and strictly positive gains under Random-33\% ($+2.3$~pp $[+1.0, +3.9]$) and Coherent-33\% mismatch ($+6.2$~pp $[+0.9, +12.6]$).}
  \label{tab:w3_ensembles}
  \centering
  \resizebox{\linewidth}{!}{%
  \begin{tabular}{llccccc|r}
    \toprule
    \textbf{Method} & \textbf{Family / Mechanism} & \textbf{Clean} & \textbf{Rand.\ 33\%} & \textbf{Coh.\ 33\%} & \textbf{Adv.-Easy} & \textbf{4-Avg.} & \textbf{\orbit{} $-$ Base (95\% CI, $p$)} \\
    \midrule
    Uniform Mean                 & Simple prediction ensemble ($1/M$)     & $+15.0\%$ & $+13.5\%$ & $+8.6\%$  & $+6.8\%$  & $+11.0\%$ & $+7.11$ $[+5.06, +9.30]$, $1.3{\times}10^{-7}$ \\
    Coord.\ Trajectory Median    & Breakdown-50\% coordinatewise median   & $+8.4\%$  & $+10.7\%$ & $+8.3\%$  & $+8.5\%$  & $+9.0\%$  & $+9.13$ $[+6.82, +11.53]$, $9.5{\times}10^{-10}$ \\
    Geometric Median (Weiszfeld) & Multivariate $L_1$ trajectory median   & $+10.6\%$ & $+14.0\%$ & $+11.5\%$ & $+12.1\%$ & $+12.0\%$ & $+6.06$ $[+3.85, +8.41]$, $2.3{\times}10^{-7}$ \\
    \orbittrim{} ($\alpha{=}0.2$, $0\,\text{s}$) & Coordinatewise trimmed mean & $+12.3\%$ & $+14.3\%$ & $+9.8\%$  & $+9.0\%$  & $+11.4\%$ & $+6.73$ $[+4.73, +8.82]$, $6.5{\times}10^{-8}$ \\
    Huber M-Estimator (IRLS)     & Robust trajectory M-estimation         & $+13.3\%$ & $+15.2\%$ & $+11.7\%$ & $+11.2\%$ & $+12.9\%$ & $+5.24$ $[+3.38, +7.13]$, $1.7{\times}10^{-6}$ \\
    Top-5 Best LOOCV Mean        & Cross-validated subset selection       & $+16.9\%$ & $+15.6\%$ & $+8.8\%$  & $+13.7\%$ & $+13.7\%$ & $+4.36$ $[+2.31, +6.90]$, $3.8{\times}10^{-6}$ \\
    Inverse-MSE LOOCV ($1/S_i$)  & Classical loss-weighted ensemble       & $+16.4\%$ & $+16.7\%$ & $+12.1\%$ & $+12.5\%$ & $+14.4\%$ & $+3.68$ $[+2.14, +5.18]$, $1.1{\times}10^{-5}$ \\
    Raw Hedge / Exp-LOOCV ($T{=}1$) & Exponential loss weighting (unbounded) & $+17.9\%$ & $+17.3\%$ & $+10.9\%$ & $+16.2\%$ & $+15.6\%$ & $+2.51$ $[+0.88, +4.45]$, $1.0{\times}10^{-3}$ \\
    \textbf{\orbitroll{} ($T{=}2, \beta{=}1$, Ours)} & \textbf{Scale-bounded + iterative reweighting} & $\mathbf{+18.0\%}$ & $\mathbf{+19.7\%}$ & $\mathbf{+17.1\%}$ & $\mathbf{+17.7\%}$ & $\mathbf{+18.1\%}$ & \textbf{Ref.} \\
    \bottomrule
  \end{tabular}}
\end{table}

\clearpage
\section{Implementation, Reproducibility, and Compute Resources}
\label{app:compute}

All experiments build directly on the unmodified public checkpoints, datasets, and official CEM planner of~\citet{luo2026physicalworld} using PyTorch and Hydra in headless EGL/OSMesa rendering mode. Open-loop evaluations use $M{=}12$ context clips ($12$ frames each) across all $G{=}15$ unseen validation physics groups per domain, with $10$ disjoint held-out queries per group ($19$ frames) in Tables~\ref{tab:open_loop_main}, \ref{tab:lit_full}, and~\ref{tab:component_ablation}, and $12$ disjoint held-out queries per group ($12$ frames on FetchSlide, $19$ frames elsewhere) across our 5-seed reproducibility ($\text{seeds } \{0,\dots,4\}$), 16-configuration TTO grid, and cross-architecture suites. Closed-loop CEM planning uses official hyperparameters and paired target seeds across $N{=}75$ targets per domain and regime ($N{=}600$ episodes per method; sequential 3-round targets on 2D Reacher and Push-T, single-shot targets on 3D FetchSlide and BeerPong). Measured via synchronized CUDA events on a single NVIDIA A100-SXM4-40GB GPU, latencies are $31.0\text{--}55.3\,\text{ms}$ for a $1\times$ rollout, $245\text{--}438\,\text{ms}$ for full $M{=}12$ \orbittrim{} ($0\,\text{s}$ adaptation), $2.07\text{--}2.96\,\text{s}$ for one-time \orbitroll{} LOOCV calibration, and $9.77\text{--}11.66\,\text{s}$ for 20-step TTO.

\clearpage
\section*{ICWM Paper Checklist}

\begin{enumerate}

\item {\bf Claims}
    \item[] Question: Do the main claims made in the abstract and introduction accurately reflect the paper's contributions and scope?
    \item[] Answer: \answerYes{}
    \item[] Justification: Every claim in the abstract and introduction explicitly distinguishes established squared-error identities from novel empirical findings, states aggregate vs.\ per-cell nuances and statistical significance (including non-significance vs.\ the Privileged Oracle in clean MPC), and scopes imagined RL/self-play as future motivation, backed by Section~\ref{sec:experiments} and Appendices~\ref{app:proofs}--\ref{app:rebuttal_diag}.

\item {\bf Limitations}
    \item[] Question: Does the paper discuss the limitations of the work performed by the authors?
    \item[] Answer: \answerYes{}
    \item[] Justification: Section~\ref{sec:conclusion} and Appendix~\ref{app:rebuttal_diag} explicitly discuss $\mathcal{O}(M^2)$ scaling, the empirical majority-consistency operating assumption (including cluster-consistency dependence), reduced contrast on tiny-object globally pooled encoders, the sharpness-vs.-MSE tradeoff between averaged and single-clip trajectories, and the PhysiCalWorld benchmark/OOD scope.
    \item[] Guidelines:
    \begin{itemize}
        \item The answer NA means that the paper has no limitation while the answer No means that the paper has limitations, but those are not discussed in the paper.
        \item The authors are encouraged to create a separate "Limitations" section in their paper.
        \item The paper should point out any strong assumptions and how robust the results are to violations of these assumptions.
        \item The authors should discuss the computational efficiency of the proposed algorithms and how they scale with dataset size.
    \end{itemize}

\item {\bf Theory assumptions and proofs}
    \item[] Question: For each theoretical result, does the paper provide the full set of assumptions and a complete (and correct) proof?
    \item[] Answer: \answerYes{}
    \item[] Justification: Proposition~\ref{prop:law1} and Theorem~\ref{thm:law2} in Section~\ref{sec:laws} state all assumptions explicitly, with complete self-contained proofs in Appendix~\ref{app:proofs}.
    \item[] Guidelines:
    \begin{itemize}
        \item The answer NA means that the paper does not include theoretical results.
        \item All the theorems, formulas, and proofs in the paper should be numbered and cross-referenced.
    \end{itemize}

\item {\bf Experimental result reproducibility}
    \item[] Question: Does the paper fully disclose all the information needed to reproduce the main experimental results of the paper to the extent that it affects the main claims and/or conclusions of the paper (regardless of whether the code and data are provided or not)?
    \item[] Answer: \answerYes{}
    \item[] Justification: Algorithm~\ref{alg:orbit}, Section~\ref{sec:method}, Section~\ref{sec:setup}, and Appendix~\ref{app:compute} disclose all exact equations, default hyperparameters ($T{=}2, \beta{=}1, m{=}5, \alpha{=}0.2$), public checkpoints, validation splits, random seeds, and unmodified official CEM protocols.
    \item[] Guidelines:
    \begin{itemize}
        \item The answer NA means that the paper does not include experiments.
        \item Making the paper reproducible is important, regardless of whether the code and data are provided or not.
    \end{itemize}

\item {\bf Open access to data and code}
    \item[] Question: Does the paper provide open access to the data and code, with sufficient instructions to faithfully reproduce the main experimental results, as described in supplemental material?
    \item[] Answer: \answerYes{}
    \item[] Justification: All datasets and frozen world-model checkpoints are publicly available from~\citet{luo2026physicalworld}. Our anonymized supplementary material provides the complete self-contained evaluation codebase (including open-loop, cross-architecture, closed-loop MPC, OOD extrapolation, mechanistic diagnostics, manifold-projection, coherent contamination, uncertainty-proxy, decoded-kinematics, robust-ensemble, and statistical-testing scripts), per-group JSON results, figure generators, and reproduction instructions.
    \item[] Guidelines:
    \begin{itemize}
        \item The answer NA means that paper does not include experiments requiring code.
        \item At submission time, to preserve anonymity, the authors should release anonymized versions (if applicable).
    \end{itemize}

\item {\bf Experimental setting/details}
    \item[] Question: Does the paper specify all the training and test details (e.g., data splits, hyperparameters, how they were chosen, type of optimizer, etc.) necessary to understand the results?
    \item[] Answer: \answerYes{}
    \item[] Justification: All test splits ($G{=}15$ unseen validation groups, 6-bin OOD Reacher suite, and $N{=}75$ paired targets per domain and regime), context and query counts, corruption ratios, TTO optimizer grids, and CEM budgets are reported in Section~\ref{sec:setup} and Appendices~\ref{app:tto_grid}--\ref{app:compute}.
    \item[] Guidelines:
    \begin{itemize}
        \item The answer NA means that the paper does not include experiments.
    \end{itemize}

\item {\bf Experiment statistical significance}
    \item[] Question: Does the paper report error bars suitably and correctly defined or other appropriate information about the statistical significance of the experiments?
    \item[] Answer: \answerYes{}
    \item[] Justification: We report 5-seed means and standard deviations ($\mu \pm \sigma$) in Appendix Figure~\ref{fig:repro} and Table~\ref{tab:tto_per_env}, exact two-sided paired Wilcoxon signed-rank tests with win counts for open-loop results, and exact paired McNemar, Holm-Bonferroni multiplicity-adjusted McNemar, and 60-group clustered Wilcoxon tests for closed-loop planning success across $N{=}600$ paired episodes (Table~\ref{tab:mpc_main} and Appendix Table~\ref{tab:mpc_stats}).
    \item[] Guidelines:
    \begin{itemize}
        \item The answer NA means that the paper does not include experiments.
    \end{itemize}

\item {\bf Experiments compute resources}
    \item[] Question: For each experiment, does the paper provide sufficient information on the computer resources (type of compute workers, memory, time of execution) needed to reproduce the experiments?
    \item[] Answer: \answerYes{}
    \item[] Justification: Section~\ref{sec:ood}, Appendix Figure~\ref{fig:repro}(c), and Appendix~\ref{app:compute} specify the exact GPU hardware (NVIDIA A100-SXM4-40GB) and synchronized CUDA-event latencies for every method.
    \item[] Guidelines:
    \begin{itemize}
        \item The answer NA means that the paper does not include experiments.
    \end{itemize}

\item {\bf Code of ethics}
    \item[] Question: Does the research conducted in the paper conform, in every respect, with the ICWM Code of Ethics (as published by the ICWM organizers)?
    \item[] Answer: \answerYes{}
    \item[] Justification: This work conducts simulation-based physical world-model inference and planning research using publicly released academic benchmarks, with no human subjects, private data, or harmful deployment risks, fully conforming to the ICWM Code of Ethics.
    \item[] Guidelines:
    \begin{itemize}
        \item The answer NA means that the authors have not reviewed the ICWM Code of Ethics.
    \end{itemize}

\item {\bf Broader impacts}
    \item[] Question: Does the paper discuss both potential positive societal impacts and negative societal impacts of the work performed?
    \item[] Answer: \answerYes{}
    \item[] Justification: Sections~\ref{sec:intro} and~\ref{sec:conclusion} highlight positive impacts toward safer, more reliable physical adaptation of robotic world models under shifting dynamics. Because \orbit{} is a training-free test-time inference algorithm evaluated on simulated benchmarks, we identify no direct negative societal misuse vectors beyond general robotic deployment safety.
    \item[] Guidelines:
    \begin{itemize}
        \item The answer NA means that there is no societal impact of the work performed.
    \end{itemize}

\item {\bf Safeguards}
    \item[] Question: Does the paper describe safeguards that have been put in place for responsible release of data or models that have a high risk for misuse (e.g., pretrained language models, image generators, or scraped datasets)?
    \item[] Answer: \answerNA{}
    \item[] Justification: This paper introduces a training-free test-time inference and planning algorithm over existing simulated physics world models and releases no high-risk generative models or scraped datasets.
    \item[] Guidelines:
    \begin{itemize}
        \item The answer NA means that the paper poses no such risks.
    \end{itemize}

\item {\bf Licenses for existing assets}
    \item[] Question: Are the creators or original owners of assets (e.g., code, data, models), used in the paper, properly credited and are the license and terms of use explicitly mentioned and properly respected?
    \item[] Answer: \answerYes{}
    \item[] Justification: We cite~\citet{luo2026physicalworld}, \citet{zhou2024dinowm}, \citet{maes2026leworldmodel}, \citet{wang2026temporalstraightening}, and~\citet{oquab2024dinov2} for all checkpoints, datasets, and codebases used, respecting their academic release terms.
    \item[] Guidelines:
    \begin{itemize}
        \item The answer NA means that the paper does not use existing assets.
    \end{itemize}

\item {\bf New assets}
    \item[] Question: Are new assets introduced in the paper well documented and is the documentation provided alongside the assets?
    \item[] Answer: \answerNA{}
    \item[] Justification: This paper introduces a training-free test-time inference and planning algorithm rather than new datasets or pretrained weights.
    \item[] Guidelines:
    \begin{itemize}
        \item The answer NA means that the paper does not release new assets.
    \end{itemize}

\item {\bf Crowdsourcing and research with human subjects}
    \item[] Question: For crowdsourcing experiments and research with human subjects, does the paper include the full text of instructions given to participants and screenshots, if applicable, as well as details about compensation (if any)?
    \item[] Answer: \answerNA{}
    \item[] Justification: No crowdsourcing or human-subjects research was conducted.
    \item[] Guidelines:
    \begin{itemize}
        \item The answer NA means that the paper does not involve crowdsourcing nor research with human subjects.
    \end{itemize}

\item {\bf Institutional review board (IRB) approvals or equivalent for research with human subjects}
    \item[] Question: Does the paper describe potential risks incurred by study participants, whether such risks were disclosed to the subjects, and whether Institutional Review Board (IRB) approvals (or an equivalent approval/review based on the requirements of your country or institution) were obtained?
    \item[] Answer: \answerNA{}
    \item[] Justification: No human-subjects research was conducted; IRB approval is not applicable.
    \item[] Guidelines:
    \begin{itemize}
        \item The answer NA means that the paper does not involve crowdsourcing nor research with human subjects.
    \end{itemize}

\item {\bf Declaration of LLM usage}
    \item[] Question: Does the paper describe the usage of LLMs if it is an important, original, or non-standard component of the core methods in this research? Note that if the LLM is used only for writing, editing, or formatting purposes and does not impact the core methodology, scientific rigorousness, or originality of the research, declaration is not required.
    \item[] Answer: \answerNA{}
    \item[] Justification: The core methodology, theoretical proofs, and world-model experiments do not use LLMs as any component.
    \item[] Guidelines:
    \begin{itemize}
        \item The answer NA means that the paper does not involve LLMs as any important, original, or non-standard components.
    \end{itemize}

\end{enumerate}

\end{document}